%% file: acl_latex.tex
\documentclass{aifrontiers}
\usepackage{aifrontiers}

\usepackage[utf8]{inputenc}
\usepackage{booktabs}
\usepackage{graphicx}
\graphicspath{{figures/}}
\usepackage{multirow}
\usepackage{longtable}
\usepackage{enumitem}
\usepackage{pifont}
\usepackage{colortbl}
\usepackage{float}
\usepackage{amsthm}
\tcbuselibrary{raster,skins,breakable,hooks,theorems,fitting,listingsutf8,external,magazine,vignette,poster}
\newtcolorbox{diagnosticbox}{
  colback=gray!5, colframe=gray!60, boxrule=0.4pt,
  left=6pt, right=6pt, top=4pt, bottom=4pt,
  fontupper=\small, sharp corners,
  borderline west={2pt}{0pt}{black!50}
}
\usepackage{makecell}
\usepackage{wrapfig}
\usepackage{tikz}
\usetikzlibrary{arrows.meta, positioning, fit, backgrounds, shapes.geometric, calc, shadows.blur}

\usepackage{threeparttable}
\usepackage[utf8]{inputenc}
\usepackage[T1]{fontenc}
\usepackage{amsmath, amssymb, amsthm}
\usepackage{mathtools}
\usepackage{bm}
\usepackage{algorithm}
\usepackage{algpseudocode}
\usepackage{hyperref}
\usepackage{cleveref}
\usepackage{booktabs}

\newcommand{\R}{\mathbb{R}}
\newcommand{\E}{\mathbb{E}}
\newcommand{\Prob}{\mathrm{Pr}}
\newcommand{\ind}[1]{\mathbf{1}\{#1\}}
\newcommand{\softmax}{\operatorname{softmax}}
\newcommand{\argmax}{\operatorname*{arg\,max}}

\newcommand{\Vocab}{\mathcal{V}}
\newcommand{\Yspace}{\mathcal{Y}}

\newcommand{\prefixmarker}{\mathrm{PSI}}

\newtheorem{proposition}{Proposition}
\newtheorem{remark}{Remark}
\theoremstyle{definition}

\usepackage{booktabs}
\usepackage{graphicx}
\usepackage[table]{xcolor}

\colorlet{pipGreenDk}{green!60!black}
\colorlet{pipGreen}{green!70!black}
\colorlet{pipGreenTeal}{green!60!teal}
\colorlet{pipBlue}{blue!70}
\colorlet{pipBlueCyan}{blue!60!cyan}
\colorlet{pipOrange}{orange!80!black}
\colorlet{pipRed}{red!70!black}
\colorlet{pipTeal}{teal!80!black}
\colorlet{pipViolet}{violet!70}
\colorlet{pipVioletLt}{violet!60}
\colorlet{pipVioletDk}{violet!80!black}
\tikzset{
    stagebox/.style={draw=#1!50!black, rounded corners=8pt, inner sep=10pt,
                     line width=1pt, fill=#1!4},
    stagebox/.default=gray,
    snum/.style={circle, fill=#1!70!black, text=white, font=\large\bfseries,
                 minimum size=0.6cm, inner sep=0pt},
    snum/.default=blue,
    stitle/.style={font=\Large\bfseries\sffamily, color=#1!70!black},
    stitle/.default=blue,
    mybox/.style={draw=#1!50!black, rounded corners=4pt, minimum height=0.8cm,
                align=center, font=\footnotesize, fill=#1!8, thick},
    mybox/.default=gray,
    iconbox/.style={draw=#1!40!black, rounded corners=3pt, minimum size=0.7cm,
                    align=center, font=\scriptsize, fill=#1!6},
    grplabel/.style={font=\footnotesize\bfseries\sffamily, color=#1!60!black},
    grpbox/.style={draw=#1!30!black, rounded corners=4pt, fill=#1!4,
                   dashed, line width=0.6pt, inner sep=6pt},
}

\definecolor{darkblue}{rgb}{0, 0, 0.5}
\hypersetup{colorlinks=true, citecolor=darkblue, linkcolor=darkblue, urlcolor=darkblue}

\newtcolorbox{findingbox}{
  colback=gray!4, colframe=gray!40, boxrule=0.3pt,
  left=6pt, right=6pt, top=5pt, bottom=5pt,
  fontupper=\small, sharp corners,
  borderline west={2pt}{0pt}{black!60}
}

\renewcommand{\AIFLogo}{%
  \raisebox{-0.3ex}{\includegraphics[height=1.4em]{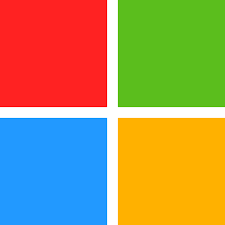}}%
  \hspace{0.6em}%
  {\sffamily\bfseries\large Microsoft}%
}

\title{Reasoning-Privileged Answer-First Tuning: Zero-Decode Language Models for Efficient Decision Tasks}
\shorttitle{Reasoning-Privileged Answer-First Tuning: Zero-Decode Language Models for Efficient Decision Tasks}
\author{
    Longchao Da\thanks{Corresponding author: \texttt{longchaoda@microsoft.com}.}, Yuying Wang, Peiyang Hong,  Abhishek Tiwari, Mengnan Zhao, \\ Juan Carlos Angeles Ceron, Nandhini Kohareswaran
, Ritwik Saxena\\
    {\normalsize Microsoft
    }
}

\date{2026}

\begin{document}

\input{text/0_abstract}

\maketitle
\input{text/1_introduction}
\input{text/2_related_work}
\input{text/3_method}
\input{text/4_experiments}
\input{text/5_discussion}
\input{text/6_conclusion}

\bibliographystyle{plainnat}
\bibliography{custom}

\appendix
\input{text/7_appendix}

\end{document}

%% file: text/0_abstract.tex
\begin{abstract}
As small language models (SLMs) are shown to have strong semantic understanding across various tasks, they are increasingly deployed in service scenarios (SLM-as-Service), placing stringent requirements on inference throughput. However, the commonly used reasoning-first paradigm introduces substantial autoregressive decoding overhead: although explicit reasoning can generally improve answer quality, the final task decision is only available after the reasoning sequence is generated. This motivates the work to revisit the output structure itself as an inference optimization opportunity. We first show that redesigning the output order from reasoning-first to answer-first exposes the task decision before autoregressive decoding, creating more room for inference optimization. However, naive answer-first SFT can degrade quality since pre-answer reasoning provides useful decision supervision. To address this, we propose \textbf{\textcolor{black}{Reasoning-Privileged Answer-First (RPAF)}} tuning, a learning framework that transfers reasoning-informed decision signals from a teacher to an answer-first student, enabling the student to compete or exceed reasoning-first quality while retaining immediate decision access. We further introduce Prefill-Softmax Inference (PSI), which directly reads task-specific label logits from a single forward pass and completely removes autoregressive decoding, while still allowing reasoning to be generated on demand for post-hoc explainability and continual optimization. We validate this paradigm across decision tasks such as matching, multi-choice QA, and relevance ranking, and observe obvious throughput improvement compared with other baselines. The code will be released. %
\end{abstract}

%% file: text/1_introduction.tex
\section{Introduction}
\label{sec:intro}

\begin{figure}[h!]
    \centering
    \includegraphics[width=0.99\linewidth]{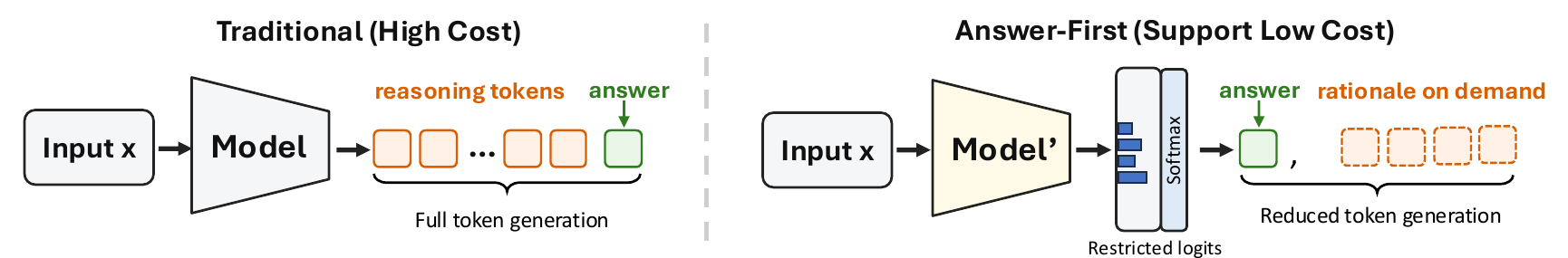}
    \caption{The comparison of two language model generation paradigms: the traditional version (left)'s answer generation only awaits the completion of reasoning tokens, while we argue that the answer-first generation (right) provides more space to optimize the reasoning latency.}
    \label{fig:rpaf_intro}
\end{figure}

Small language models (SLMs) are increasingly attractive for practical
language-model services because they offer substantially lower computational
and memory requirements than larger models while retaining strong semantic
understanding~\citep{lu2024small}. Thus, they are suitable for high-volume decision
tasks, where a model repeatedly maps an input to one of a small number of
discrete outcomes, such as matching, relevance classification, safety
assessment, or intent detection. In these settings, inference latency and
throughput can be as important as the output quality, especially when the model is invoked at
large scale~\citep{wang2025comprehensive}.

A common way to improve language-model decision quality is to generate an
explicit rationale before producing the final answer~\citep{wei2022chain}. Chain-of-thought
reasoning and rationale-based supervision can provide useful intermediate
structure and often improve the resulting prediction
\citep{hsieh2023distilling,ho2023reasoning,magister2023teaching}.
The reasoning-first output order, however, is not matched to the needs of high-throughput decision services. Even when the downstream system needs only
a class label, the model must first autoregressively generate the entire
reasoning sequence before the decision becomes available. As reasoning becomes
longer, this introduces a sequence of dependent decoding steps and restricts the efficiency.

Such observation motivates a different question: rather than only making
reasoning generation faster, can we change \emph{where reasoning appears in
the computation}? We start by moving the task decision ahead of the rationale,
resulting in an \emph{answer-first} output structure. The model therefore
produces its class decision before any optional explanation. More importantly,
this ordering exposes the decision at the first task-specific output position,
creating an opportunity to obtain the prediction directly from the model's
prefill logits without autoregressive generation.

Simply reversing the output order, however, introduces a quality challenge.
A reasoning-first model makes its final decision after observing the rationale,
whereas a naive answer-first model must decide without this intermediate
reasoning context. The rationale may contain information that helps separate
ambiguous classes~\citep{da2025understanding}, so removing it from the pre-decision context can weaken the
learned decision boundary~\citep{zhang2025clarify}. We therefore do not treat reasoning as unnecessary.
Instead, we ask whether reasoning can remain useful \emph{during training}
without remaining mandatory \emph{during inference}.

To achieve this, we propose \emph{Reasoning-Privileged Answer-First} (RPAF),
a training framework in which a frozen teacher predicts after observing a
rationale, while an answer-first student must predict directly from the
original input. RPAF transfers the teacher's reasoning-informed distribution
only over the task labels at the decision position. We further introduce a
correctness gate that suppresses distillation when the teacher's predicted
class disagrees with the ground-truth label. The student is therefore trained
to benefit from reasoning-informed supervision without requiring the rationale
before making its own decision. Unlike rationale distillation methods that
teach a smaller model to reproduce or shorten reasoning traces
\citep{hsieh2023distilling,ho2023reasoning,magister2023teaching,
chen2025skipthinking}, RPAF moves rationale generation completely outside the
default decision path.

We then introduce \emph{Prefill-Softmax Inference} (PSI), which exploits the
answer-first structure at deployment. Instead of generating the answer token,
PSI performs a single prefill forward pass, reads the logits corresponding to
the task's class labels, and directly returns the highest-scoring class and its
associated confidence. No output token needs to be autoregressively decoded.
The same formulation naturally supports both binary and multi-class decision
tasks. When an explanation is useful, the answer-first model can still
continue generation after the decision to produce a post-hoc rationale;
reasoning therefore becomes an optional capability rather than a mandatory
computational prerequisite.

RPAF and PSI are complementary co-design architectures. RPAF addresses the \emph{quality} challenge
created by moving reasoning after the answer, while PSI exploits this new
output structure to address the \emph{inference} cost. The framework is also
orthogonal to serving optimizations such as speculative decoding and efficient
KV-cache management \citep{leviathan2023fast,kwon2023efficient}: these methods
accelerate autoregressive generation, whereas our default decision path removes
autoregressive generation altogether.

Our main contributions are:
\begin{itemize}
    \item We identify \emph{output ordering} as an inference-design dimension
    for language-model decision tasks and show how answer-first prediction
    moves reasoning outside the decision-time critical path.

    \item We propose \emph{Reasoning-Privileged Answer-First} (RPAF), which
    transfers a reasoning-informed teacher distribution to an answer-first
    student using restricted task-label distillation and a correctness gate.

    \item We introduce \emph{Prefill-Softmax Inference} (PSI), which directly
    reads the task-label distribution from a single prefill forward pass and
    returns a decision with zero autoregressive decode steps, while preserving
    optional post-hoc rationale generation.

    \item We evaluate the framework on both binary, multi-class and relevance ranking
    tasks and show that moving reasoning from mandatory inference-time
    computation to training-time privileged supervision can provide a
    substantially more efficient quality--throughput trade-off.
\end{itemize}

%% file: text/2_related_work.tex
\section{Related Work}
\label{sec:related}

\paragraph{Knowledge distillation.}
Knowledge distillation transfers information from a teacher model to a
student, classically by encouraging the student to match the teacher's soft
output distribution in addition to ground-truth supervision
\citep{hinton2015distilling}. Distillation has subsequently been connected to
learning with privileged information, where additional information available
during training can improve a predictor that will not observe that information
at test time \citep{vapnik2009new,lopezpaz2016unifying}.
Recent studies on on-policy distillation address the distribution mismatch
between training and inference by providing teacher supervision over
student-generated trajectories \citep{agarwal2024onpolicy}.
On-Policy Self-Distillation further introduces privileged reasoning context
into the teacher policy while supervising the student along its own
rollouts \citep{zhao2026selfdistilled}.
Privileged Information Distillation similarly investigates knowledge transfer
between policies with asymmetric access to information in multi-turn agentic
environments \citep{penaloza2026privileged}.
RPAF follows the general teacher-student principle but specializes it to
language-model decision tasks. Rather than distilling complete output
sequences or intermediate trajectories, RPAF transfers the teacher's
reasoning-conditioned distribution over task labels at a single decision
position, without requiring student-generated rollouts.

\paragraph{Rationale and chain-of-thought distillation.}
Natural-language explanations have been explored as both additional training
supervision and optional justifications for model predictions
\citep{camburu2018esnli}.
A large body of subsequent work uses rationales generated by stronger models
to improve smaller models. Distilling Step-by-Step augments task supervision
with teacher-generated rationales through multi-task learning without
requiring rationale generation before label prediction at inference time
\citep{hsieh2023distilling}. Fine-tune-CoT treats large language models as
reasoning teachers for smaller models \citep{ho2023reasoning}, while Teaching
Small Language Models to Reason similarly trains students on teacher-generated
chains of thought \citep{magister2023teaching}. More recent work such as
Skip-Thinking reduces reasoning overhead through chunk-wise reasoning
distillation \citep{chen2025skipthinking}.
While these approaches exploit rationales as additional supervision or
improve the efficiency of explicit reasoning, RPAF specifically transfers
the decision distribution obtained by conditioning the teacher on a rationale.
This complements direct rationale supervision and allows the student to
make a decision before generating any optional explanation.

\paragraph{Internalizing explicit reasoning.}
Several works investigate whether costly explicit reasoning can be compiled
into a faster model. Distilling System 2 into System 1 trains a model to
internalize improvements obtained from more deliberate System-2 procedures
so that they can be produced through a faster System-1 generation
\citep{yu2024distilling}. Implicit chain-of-thought methods similarly seek to
perform reasoning without emitting the full natural-language trace.
Deng et al.\ distil explicit reasoning into intermediate hidden states
\citep{deng2023implicit}, while subsequent work gradually removes explicit
chain-of-thought steps during training to encourage their internalization
\citep{deng2024explicit}. RPAF shares the goal of removing explicit
pre-answer reasoning but differs in its learning objective.
Instead of requiring the student to internalize or reproduce intermediate
reasoning trajectories, RPAF focuses on transferring their implications for
the final task decision. The resulting decision can be obtained directly
from prefill logits without autoregressively generating an answer sequence.

\paragraph{Label-token prediction and calibration.}
Language models have long been used for classification by associating
classes with verbalizers or label tokens and comparing their probabilities
\citep{schick2021exploiting, liu2025uncertainty}. Prompted language-model classification can
be sensitive to biases in these label probabilities, motivating calibration
methods such as contextual calibration \citep{zhao2021calibrate}.
Related approaches have also been explored in relevance ranking.
FIRST directly ranks candidate documents using the vocabulary logits
at the first candidate identifier position, avoiding full ranking sequence
generation \citep{reddy2024first}. DecisionRank further investigates
item-space on-policy distillation for transferring generative ranking
knowledge to decision models \citep{wu2026decisionrank}.
PSI builds upon the general principle of direct logit readout.
Its distinguishing feature within RPAF is the joint design of training and
inference around the same decision position, where the student learns a
reasoning-conditioned teacher distribution that can be accessed without
autoregressive decoding. The restricted class probabilities additionally
provide a confidence signal for optional selective routing and may be
calibrated when required.

\paragraph{Correctness filtering and privileged supervision.}
Filtering unreliable reasoning supervision has been explored in
self-training and distillation~\citep{da2024llm}. STaR retains or regenerates rationales based
on whether they lead to the correct final answer \citep{zelikman2022star}.
GATES studies self-distillation under asymmetric privileged context and
uses agreement among privileged teacher trajectories to determine when
supervision is reliable in the absence of ground-truth labels
\citep{stein2026gates}. In contrast, RPAF exploits available task labels
through a simple correctness gate that retains the teacher's privileged
distribution only when its preferred decision agrees with the ground truth.
The filtering mechanism therefore operates directly on decision supervision
rather than on the selection or regeneration of complete reasoning traces.

\paragraph{Efficient language-model serving.}
A separate line of work accelerates language-model inference at the systems
level. Speculative decoding reduces sequential decoding latency by using
a cheaper model to propose multiple tokens that are verified by the
target model \citep{leviathan2023fast}. PagedAttention and vLLM improve
serving throughput through efficient KV-cache memory management and more
effective batching \citep{kwon2023efficient}. Quantization, optimized
kernels, continuous batching, and early-exit techniques provide additional
ways to reduce inference cost.
Rather than accelerating autoregressive generation itself, PSI removes
the decoding stage from the default inference path for decision tasks
with predefined output spaces. Applicable serving optimizations remain
complementary to our approach and can further accelerate the underlying
prefill computation or optional rationale generation.

\begin{figure}[h!]
    \centering
    \includegraphics[width=1\linewidth]{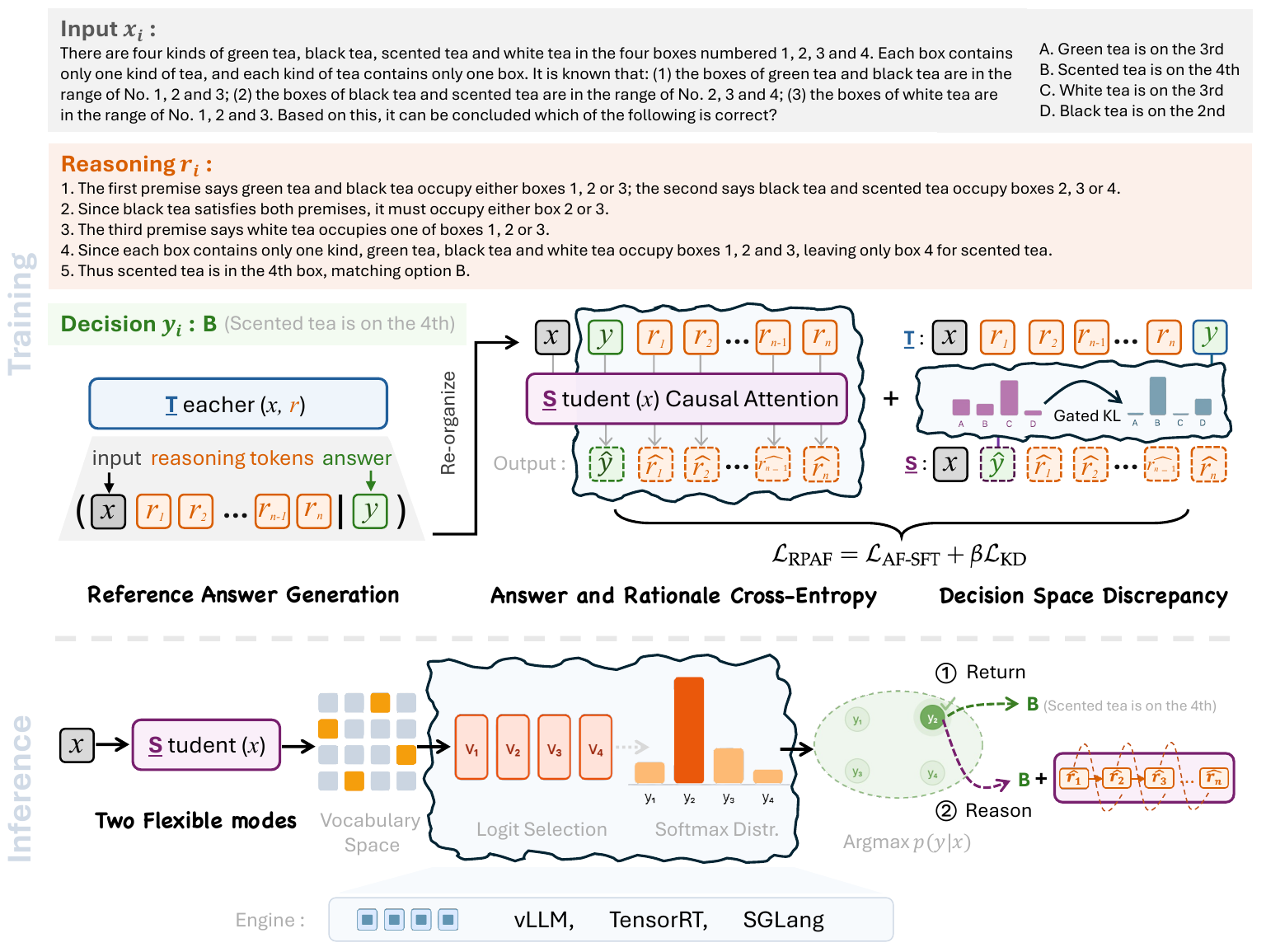}
    \caption{Overview of the proposed reasoning-privileged answer-first
    framework. During training, RPAF exploits reference rationales in two
    complementary ways: (1) answer-first supervised fine-tuning jointly
    supervises answer and rationale tokens through cross-entropy, and
    (2) reasoning-privileged knowledge distillation aligns the student's
    pre-reasoning decision distribution with the teacher's post-reasoning
    decision distribution through a correctness-gated KL divergence.
    During inference, a predefined token map extracts task-specific logits
    from the vocabulary space, followed by restricted softmax and
    decision selection. The trained student supports two flexible
    inference modes: directly returning the decision without autoregressive
    decoding, or optionally activating the decoding process to generate
    a rationale after the task decision.}
    \label{fig:rpaf_overview}
\end{figure}

%% file: text/3_method.tex
\section{Method}

\label{sec:method}

We want to preserve the decision quality enabled by explicit reasoning while removing reasoning generation from the latency-critical inference path. We consider a general $C$-class decision problem and develop a four-stage framework that separates the role of reasoning during training from the cost
of reasoning at inference time.

First, we reformulate the standard reasoning-first output order into an
answer-first factorisation (\S\ref{subsec:afsft}), which exposes the task
decision before rationale generation. Second, we introduce
\emph{Reasoning-Privileged Answer-First} (RPAF;
\S\ref{subsec:rpaf}), which transfers reasoning-informed decision signals
from a frozen reasoning-first teacher to an answer-first student through
correctness-gated knowledge distillation. Third, we introduce
\emph{Prefill-Softmax Inference} (PSI; \S\ref{subsec:psi}), which directly
reads the posterior over task labels from a single prefill forward pass and
therefore requires zero autoregressive decode steps. Finally, an optional
confidence-threshold routing mechanism (\S\ref{subsec:routing}) materialises
post-hoc reasoning only for uncertain inputs or when additional downstream
computation is desired~\citep{yao2026langmarl}.

The central principle is that reasoning need not disappear from the learning
process in order to disappear from the decision-time critical path. During
training, reasoning can serve as privileged information for improving the
decision boundary. At deployment, the answer-first student exposes the
decision directly from its prefill logits, while rationale generation remains
available only when explicitly requested.

\subsection{Preliminaries and Notation}
\label{subsec:prelim}

\paragraph{Task.}
We consider a general $C$-class decision task. Each input
$x \in \mathcal{X}$ is associated with a target label
\[
    y \in \Yspace
    =
    \{y_1,y_2,\ldots,y_C\},
\]
where $C \geq 2$.
The binary setting is recovered as the special case $C=2$.

Each training example is additionally associated with a natural-language
rationale
$r \in \Sigma^*$
that provides reasoning relevant to the target decision. Our training set is
therefore
\[
    \mathcal{D}
    =
    \{(x_i,y_i,r_i)\}_{i=1}^{N}.
\]

The formulation is agnostic to the semantics and structure of $x$:
the input may contain text, structured attributes, multiple records, or other
task-specific information. Concrete binary and multi-class instantiations are
introduced only in the experimental evaluation.

\paragraph{Backbone.}
Let
$f_\theta:\Vocab^*\rightarrow\R^{|\Vocab|}$
denote a causal language model with vocabulary $\Vocab$ and parameters
$\theta$. For a token sequence
$w=(w_1,\ldots,w_T)\in\Vocab^T$, we write
$f_\theta(w)\in\R^{T\times|\Vocab|}$ for the sequence of logits and
\[
    p_\theta(v\mid w_{<t})
    =
    \softmax\!\big(f_\theta(w_{<t})\big)_v,
    \qquad
    v\in\Vocab,
\]
for the next-token distribution at position~$t$.

RPAF uses two instances of this backbone:
a frozen teacher $f_{\theta_T}$ and a trainable student $f_\theta$.
The teacher is evaluated under a reasoning-privileged view, whereas the
student is trained to expose the task label before generating its rationale.

\paragraph{Chat template.}
We use a standard multi-turn chat template $\phi$ that maps role-tagged
content into a token sequence delimited by special turn markers
\[
    \alpha_{\mathrm{user}}
    =
    \texttt{<start\_of\_turn>user},
    \qquad
    \alpha_{\mathrm{model}}
    =
    \texttt{<start\_of\_turn>model}.
\]
Writing
$\pi(x):=\phi(\text{system}=s,\text{user}=x)$
for the encoded user turn and
$\omega_{\mathrm{end}}:=\texttt{<end\_of\_turn>}$,
a complete supervised sequence takes the generic form
\[
    \tau_i
    =
    \pi(x_i)
    \Vert
    \alpha_{\mathrm{model}}
    \Vert
    \psi(y_i,r_i)
    \Vert
    \omega_{\mathrm{end}},
\]
where $\psi(y,r)$ specifies how the task label and rationale are rendered
inside the assistant response.

\paragraph{Canonical label tokens.}
To make the task decision directly accessible from a single next-token
distribution, we associate each class $y_c\in\Yspace$ with a canonical
single-token representation
\[
    v_c
    :=
    \nu(y_c)
    \in
    \Vocab,
    \qquad
    c=1,\ldots,C,
\]
where $\nu:\Yspace\rightarrow\Vocab$ is a one-to-one mapping from task
labels to label tokens. We define
\[
    \Vocab_{\Yspace}
    :=
    \{v_1,v_2,\ldots,v_C\}
    \subset
    \Vocab.
\]

For tasks whose natural-language class names are tokenised into multiple
tokens, we instead assign each class a canonical one-token alias while
retaining the original class semantics in the task instruction. Both RPAF
distillation and PSI operate only on
$\Vocab_{\Yspace}$ rather than the full vocabulary.

\subsection{Stage 1: From Reasoning-First to Answer-First}
\label{subsec:afsft}

\paragraph{Reasoning-first factorisation.}
Standard reasoning-first supervision trains a model to produce a rationale
before exposing its final decision:
\begin{equation}
    p_\theta(r,y\mid x)
    =
    \underbrace{p_\theta(r\mid x)}
    _{|r|\text{ autoregressive decode steps}}
    \cdot
    \underbrace{p_\theta(y\mid x,r)}
    _{\text{decision after reasoning}}.
    \label{eq:rf-factorisation}
\end{equation}

Under this ordering, the task posterior relevant to the downstream decision
is conditioned on the generated rationale. Consequently, obtaining the
decision requires first materialising the reasoning sequence. Even when the
application ultimately consumes only a discrete class label, the full
rationale remains on the inference critical path.

\paragraph{Answer-first factorisation.}
We instead reverse the output order:
\begin{equation}
    p_\theta(y,r\mid x)
    =
    \underbrace{p_\theta(y\mid x)}
    _{\text{decision first}}
    \cdot
    \underbrace{p_\theta(r\mid x,y)}
    _{\text{optional post-hoc reasoning}}.
    \label{eq:af-factorisation}
\end{equation}

The two factorisations represent the same pair of semantic outputs but expose
the task decision at fundamentally different positions in the
autoregressive trajectory. In \cref{eq:af-factorisation},
$p_\theta(y\mid x)$ is available before any rationale token is decoded.
This structural change creates the opportunity for PSI to obtain the
decision without entering an autoregressive decoding loop.

\paragraph{Answer-first target.}
We instantiate the answer-first factorisation using
\begin{equation}
    \psi_{\mathrm{AF}}(y,r)
    :=
    \phi(\text{``Answer:\ ''})
    \Vert
    \phi(\nu(y))
    \Vert
    \phi(\text{``$\backslash$nReasoning:\ ''})
    \Vert
    \phi(r).
    \label{eq:af-target}
\end{equation}

The assistant response therefore begins with a fixed
``\texttt{Answer:}'' prefix followed immediately by one canonical class
token $v_y=\nu(y)$.
The rationale appears only after the task decision.

Let $t_A^\star(i)$ denote the position of the label token $v_{y_i}$ in
the answer-first sequence. At this position, the model directly represents
the decision distribution
$p_\theta(y\mid x_i)$
without conditioning on any previously generated rationale.

\paragraph{Naive answer-first SFT.}
A direct implementation trains the answer-first sequence using standard
teacher-forced cross-entropy:

\begin{equation}
\mathcal{L}_{\mathrm{AF-SFT}}
=
-\frac{1}{\sum_{i=1}^{N}|\mathcal{I}_i^{\mathrm{AF}}|}
\sum_{i=1}^{N}
\sum_{t\in\mathcal{I}_i^{\mathrm{AF}}}
\log p_\theta(\tau_{i,t}\mid\tau_{i,<t}).\label{eq:af_sft}
\end{equation}
Here, $\mathcal{I}_i^{\mathrm{AF}}$ denotes the set of
unmasked assistant response token positions, including
both answer and rationale tokens.
This baseline makes the task label available immediately, but it also removes
an important source of conditioning available to reasoning-first prediction.
Specifically, the reasoning-first model makes its decision according to
$p(y\mid x,r)$, whereas the answer-first model must directly estimate
$p(y\mid x)$. If the rationale contains information useful for separating
the task classes, this change can weaken the learned decision boundary.

RPAF addresses this tension by allowing reasoning to influence the
answer-first decision during training without making reasoning a prerequisite
at inference time.

\subsection{Stage 2: Reasoning-Privileged Answer-First Learning}
\label{subsec:rpaf}

RPAF transfers the reasoning-informed decision distribution of a privileged
teacher into an answer-first student. The teacher is allowed to condition on
the training rationale $r_i$ before predicting the label, while the student
must predict the same label directly from $x_i$.

The resulting asymmetric training problem is
\[
    \textcolor{black}{p^S(y\mid x)}
    \approx
    \textcolor{black}{p^T(y\mid x,r)},
\]
where the privileged variable $r$ is available only during training.

\paragraph{Reasoning-privileged teacher.}
We first obtain a reasoning-first teacher $f_{\theta_T}$ using the
conventional output ordering
\begin{equation}
    \psi_{\mathrm{RF}}(y,r)
    :=
    \phi(\text{``Reasoning:\ ''})
    \Vert
    \phi(r)
    \Vert
    \phi(\text{``$\backslash$nAnswer:\ ''})
    \Vert
    \phi(\nu(y)).
    \label{eq:rf-target}
\end{equation}
After training, the teacher parameters $\theta_T$ are frozen.

\textcolor{black}{During RPAF training, the teacher does not autoregressively
generate a rationale. Instead, the annotated training rationale $r_i$ is
supplied directly as privileged teacher-forced context. The teacher therefore
provides a reasoning-conditioned decision distribution without introducing
rationale sampling into the RPAF training loop.}
\[
    \textcolor{black}{
    \text{Teacher: }x_i+r_i+\texttt{Answer:}\rightarrow p_i^T,
    \qquad
    \text{Student: }x_i+\texttt{Answer:}\rightarrow p_i^S.}
\]
\textcolor{black}{RPAF distils the benefit of reasoning into the decision
distribution rather than distilling the rationale sequence token by token.}
\begin{equation}
    \widetilde{x}^{\,T}_i
    :=
    \pi(x_i)
    \Vert
    \alpha_{\mathrm{model}}
    \Vert
    \phi(\text{``Reasoning:\ ''})
    \Vert
    \phi(r_i)
    \Vert
    \phi(\text{``$\backslash$nAnswer:''}).
    \label{eq:teacher-prefix}
\end{equation}

We read the teacher logits at the next-token position,
\begin{equation}
    \bm{\ell}^{T}_i
    :=
    f_{\theta_T}
    \big(
        \widetilde{x}^{\,T}_i
    \big)[-1,:].
    \label{eq:teacher-logits}
\end{equation}

Rather than distilling the full vocabulary distribution, we restrict the
teacher posterior to the $C$ task-label tokens:

\begin{equation}
    \textcolor{black}{p_i^T(y_c)}
    :=
    \textcolor{black}{p^T(y_c\mid x_i,r_i)}
    =
    \frac{
        \exp(\bm{\ell}^{T}_{i,v_c})
    }{
        \sum_{j=1}^{C}
        \exp(\bm{\ell}^{T}_{i,v_j})
    },
    \qquad c=1,\ldots,C.
    \label{eq:teacher-dist}
\end{equation}

This distribution captures the teacher's relative preference among the
task classes after access to the privileged rationale.

\paragraph{Answer-first student.}
The student receives no rationale before its decision. Its label-position
prefix is
\begin{equation}
    \widetilde{x}^{\,S}_i
    :=
    \pi(x_i)
    \Vert
    \alpha_{\mathrm{model}}
    \Vert
    \phi(\text{``Answer:''}),
    \label{eq:student-prefix}
\end{equation}
with next-token logits
\begin{equation}
    \bm{\ell}^{S}_i
    :=
    f_\theta
    \big(
        \widetilde{x}^{\,S}_i
    \big)[-1,:].
    \label{eq:student-logits}
\end{equation}

The corresponding student posterior over task labels is

\begin{equation}
    \textcolor{black}{p_i^S(y_c)}
    :=
    \textcolor{black}{p^S(y_c\mid x_i)}
    =
    \frac{
        \exp(\bm{\ell}^{S}_{i,v_c})
    }{
        \sum_{j=1}^{C}
        \exp(\bm{\ell}^{S}_{i,v_j})
    },
    \qquad c=1,\ldots,C.
    \label{eq:student-dist}
\end{equation}

\textcolor{black}{For each training example $i$, $p_i^T$ and $p_i^S$ are
distributions over the same $C$-class output space. The teacher evaluates the
decision after conditioning on the privileged rationale $r_i$, whereas the
student produces its decision distribution directly from $x_i$ in the
answer-first setting.}

\paragraph{Correctness-gated distillation.}
Although privileged reasoning generally provides a stronger basis for the
decision, the teacher may still make mistakes. Unconditionally imitating its
distribution could therefore transfer an incorrect class preference to the
student.

We introduce a correctness gate
\begin{equation}
    g_i
    :=
    \ind{
        \argmax_{y\in\Yspace}
        \textcolor{black}{p_i^T(y)}
        =
        y_i
    },
    \label{eq:correctness-gate}
\end{equation}
where \textcolor{black}{$g_i=1$ only when the teacher's restricted task-label
argmax agrees with the ground-truth class}.

The reasoning-privileged distillation loss is

\begin{equation}
    \mathcal{L}_{\mathrm{KD}}
    =
    \frac{
        \sum_{i=1}^{N}
        g_i\,
        \mathrm{KL}
        \left(
            \textcolor{black}{p_i^T}
            \,\Vert\,
            \textcolor{black}{p_i^S}
        \right)
    }{
        \max\!\left(1,\sum_{i=1}^{N} g_i\right)
    }.
    \label{eq:rpaf-kd}
\end{equation}

If the teacher is incorrect, $g_i=0$ and its distillation contribution is
removed. The student nevertheless continues to receive direct supervision
from the ground-truth label. We normalize the distillation loss by the number
of teacher-correct examples rather than by the full batch size, so that the
effective strength of the KD term is not coupled to the fraction of examples
that survive the correctness gate. \textcolor{black}{If no example survives the
gate, the KD term is set to zero.}

Importantly, \cref{eq:rpaf-kd} transfers only the teacher's distribution over
the $C$ task classes. RPAF therefore distils the teacher's
\emph{decision geometry} rather than attempting to reproduce its complete
language-model distribution. This restricted output space also exactly
matches the logits consumed later by PSI.

\paragraph{Answer-first supervised objective.}
We retain the supervised objective defined in
Eq.~\eqref{eq:af_sft} with the answer-first target
$\psi_{\mathrm{AF}}(y_i,r_i)$.
Prompt tokens are excluded from the loss, and all unmasked
response tokens, including the answer, rationale, and
formatting tokens, receive equal per-token weights.

\paragraph{RPAF objective.}
The complete training objective combines answer-first supervised fine-tuning
with correctness-gated reasoning-privileged distillation:
\begin{equation}
    \mathcal{L}_{\mathrm{RPAF}}
=
\mathcal{L}_{\mathrm{AF\text{-}SFT}}
+
\beta\mathcal{L}_{\mathrm{KD}}.
\end{equation}

We use $\beta=1.0$ in all main experiments. Setting $\beta=0$ removes the
privileged teacher signal and recovers ordinary answer-first supervised
fine-tuning. We do not introduce or tune separate answer and rationale loss
coefficients.

\subsection{Stage 3: Prefill-Softmax Inference}
\label{subsec:psi}

The answer-first structure places the class decision immediately after the
fixed ``\texttt{Answer:}'' prefix. We exploit this property with
\emph{Prefill-Softmax Inference} (PSI), which directly reads the class
posterior from the prefill logits without generating any output token.

\paragraph{Prefill prefix.}
For a test input $x$, define
\begin{equation}
    \widetilde{x}
    :=
    \pi(x)
    \Vert
    \alpha_{\mathrm{model}}
    \Vert
    \phi(\text{``Answer:''})
    \in
    \Vocab^{L},
    \label{eq:prefill-prefix}
\end{equation}
where $L=|\widetilde{x}|$.

By construction, the next token after $\widetilde{x}$ is the canonical task
label in the answer-first training target.

\paragraph{Single forward pass.}
We perform one forward pass and read the logits at the final prefix position:
\begin{equation}
    \bm{\ell}
    :=
    f_\theta(\widetilde{x})[-1,:]
    \in
    \R^{|\Vocab|}.
    \label{eq:prefill-logits}
\end{equation}

No output token is sampled or generated, no autoregressive decode loop is
entered, and the KV cache produced during prefill may be discarded
immediately.

\paragraph{Restricted softmax over task labels.}
We extract the $C$ logits corresponding to
$\Vocab_{\Yspace}$ and compute
\begin{equation}
    p_\theta(y_c\mid x)
    =
    \frac{
        \exp(\bm{\ell}_{v_c})
    }{
        \sum_{j=1}^{C}
        \exp(\bm{\ell}_{v_j})
    },
    \qquad
    c=1,\ldots,C.
    \label{eq:restricted-softmax}
\end{equation}

The PSI prediction is simply
\begin{equation}
    \widehat{y}_{\prefixmarker}(x)
    =
    \argmax_{y_c\in\Yspace}
    p_\theta(y_c\mid x)
    =
    \argmax_{c\in\{1,\ldots,C\}}
    \bm{\ell}_{v_c}.
    \label{eq:psi-pred}
\end{equation}

The associated confidence is
\begin{equation}
    c_\theta(x)
    :=
    \max_{y_c\in\Yspace}
    p_\theta(y_c\mid x)
    \in
    \left[
        \frac{1}{C},
        1
    \right].
    \label{eq:psi-conf}
\end{equation}

The lower bound $1/C$ is attained when all task-label logits are equal,
while the confidence approaches $1$ as the posterior becomes concentrated
on a single class.

For $C=2$, \cref{eq:restricted-softmax} reduces to the familiar logistic
form based on the difference between the two class logits. PSI therefore
handles binary and multi-class tasks within the same formulation.

\paragraph{Equivalence with answer-first greedy generation.}
Let $\widehat{y}_{\mathrm{gen}}(x)$ denote the class label obtained through
standard greedy answer-first generation. PSI reads the same class-position
logits that would otherwise be consumed by the autoregressive decoder.

\begin{proposition}[PSI/generation equivalence]
\label{prop:equiv}
Suppose the highest-logit next token after the fixed
``\texttt{Answer:}'' prefix belongs to
$\Vocab_{\Yspace}$.
Then
\[
    \widehat{y}_{\prefixmarker}(x)
    =
    \widehat{y}_{\mathrm{gen}}(x).
\]
\end{proposition}

\begin{proof}
Greedy generation selects
\[
    \argmax_{v\in\Vocab}\bm{\ell}_v.
\]
By assumption, this token belongs to $\Vocab_{\Yspace}$.
PSI instead computes
\[
    \argmax_{v\in\Vocab_{\Yspace}}\bm{\ell}_v.
\]
Since the global maximum already lies inside the restricted label set, the
two argmax operations select the same token and therefore the same class.
\end{proof}

\begin{remark}[Empirical verification]
The condition in Proposition~1 can be verified by checking
whether the highest-logit token at the decision position
belongs to $\mathcal{V}_Y$. Under identical logits and
tie-breaking rules, this condition guarantees agreement
between PSI and greedy answer-first prediction.
\end{remark}

\paragraph{Interpretation as restricted MSP.}
The confidence $c_\theta(x)$ is a restricted maximum softmax probability
(MSP) \citep{hendrycks2017baseline}, computed over the $C$ task labels rather
than the full vocabulary.

This restriction is natural for a closed-set decision task because the
downstream prediction space is $\Yspace$, not $\Vocab$. It also avoids
letting probability mass assigned to unrelated language tokens alter the
relative posterior among the task classes.

\paragraph{Computational advantage.}
PSI executes only the prompt prefill and immediately returns a task decision.
Let $T_{\mathrm{prefill}}(L)$ denote the cost of processing an input prefix
of length $L$. Then
\begin{equation}
    T_{\prefixmarker}
    =
    T_{\mathrm{prefill}}(L).
    \label{eq:psi-cost}
\end{equation}

In contrast, conventional reasoning-first generation incurs the same
prefill followed by $K$ sequential autoregressive decode steps:
\begin{equation}
    T_{\mathrm{gen}}
    =
    T_{\mathrm{prefill}}(L)
    +
    \sum_{k=1}^{K}
    T_{\mathrm{decode}}^{(k)}.
    \label{eq:generation-cost}
\end{equation}

These decode operations are inherently sequential because token $k+1$
depends on token $k$. PSI removes this entire serial phase from the default
decision path. Importantly, its inference cost does not depend on the length
of the rationale that would otherwise have been generated; increasing the
reasoning length affects conventional generation but leaves the PSI path
unchanged after the prefill.

\subsection{Stage 4: Confidence-Threshold Routing}
\label{subsec:routing}

PSI produces both a prediction
$\widehat{y}_{\prefixmarker}(x)$
and a confidence score $c_\theta(x)$.
In applications where rationale generation or richer processing is useful
for uncertain examples, we optionally introduce a selective slow path.

For a threshold
\[
    \tau\in
    \left[
        \frac{1}{C},
        1
    \right),
\]
define
\begin{equation}
    \widehat{y}_{\tau}(x)
    =
    \begin{cases}
        \widehat{y}_{\prefixmarker}(x),
        & c_\theta(x)\geq\tau,\\
        \widehat{y}_{\mathrm{slow}}(x),
        & c_\theta(x)<\tau,
    \end{cases}
    \label{eq:routed-predictor}
\end{equation}
where $\widehat{y}_{\mathrm{slow}}$ denotes the prediction produced by the
selected slow-path procedure.

The simplest slow path continues generation from the answer-first model to
materialise its post-answer rationale. More generally, the routed subset can
be processed using additional computation such as self-consistency,
verification, or human review. Therefore, the purpose of routing is not
restricted to regenerating the same class label.

\paragraph{Risk--coverage trade-off.}
Let
\[
    S_\tau
    =
    \{x:c_\theta(x)\geq\tau\}
\]
denote the PSI fast-path subset and $\bar S_\tau$ its complement.
The coverage at threshold $\tau$ is
\begin{equation}
    \kappa(\tau)
    :=
    \Prob(x\in S_\tau)
    =
    \Prob(c_\theta(x)\geq\tau),
    \label{eq:coverage}
\end{equation}
and the selective accuracy on the retained subset is
\begin{equation}
    A_{\prefixmarker}(\tau)
    :=
    \E
    \left[
        \ind{
            \widehat{y}_{\prefixmarker}(x)=y
        }
        \,\middle|\,
        c_\theta(x)\geq\tau
    \right].
    \label{eq:selective-acc}
\end{equation}

The pair
\[
    \big(
        \kappa(\tau),
        1-A_{\prefixmarker}(\tau)
    \big)
\]
traces the classical risk--coverage curve
\citep{geifman2017selective}.

\paragraph{System accuracy.}
Let
$A_{\mathrm{slow}}(\bar S_\tau)$
denote the accuracy of the slow-path procedure on routed examples.
The overall system accuracy is
\begin{equation}
    A_{\mathrm{sys}}(\tau)
    =
    \kappa(\tau)
    A_{\prefixmarker}(\tau)
    +
    \big(
        1-\kappa(\tau)
    \big)
    A_{\mathrm{slow}}(\bar S_\tau).
    \label{eq:system-acc}
\end{equation}

\paragraph{System cost.}
Let
$T_{\prefixmarker}$
and
$T_{\mathrm{slow}}$
denote the average per-example costs of PSI and the selected slow path,
respectively, with
$T_{\mathrm{slow}}>T_{\prefixmarker}$.
The expected system cost is
\begin{equation}
    T_{\mathrm{sys}}(\tau)
    =
    \kappa(\tau)
    T_{\prefixmarker}
    +
    \big(
        1-\kappa(\tau)
    \big)
    T_{\mathrm{slow}}.
    \label{eq:system-cost}
\end{equation}

For a system budget $B>0$, the routing threshold may be selected on a
held-out set according to
\begin{equation}
    \tau^\star(B)
    =
    \argmax_{
        \tau\in[\frac{1}{C},1)
    }
    A_{\mathrm{sys}}(\tau)
    \quad
    \text{subject to}
    \quad
    T_{\mathrm{sys}}(\tau)
    \leq
    B.
    \label{eq:tau-star}
\end{equation}

\begin{remark}[Calibration]
The restricted MSP $c_\theta(x)$ is not required to be perfectly calibrated
in the sense that its numerical value equals empirical correctness
probability. For selective routing, the primary requirement is that confidence
provides a useful ranking of examples by expected reliability. If calibrated
probabilities are required, standard post-hoc calibration methods may be
applied on a held-out set.
\end{remark}

\subsection{Combined Algorithm}
\label{subsec:algo}

Algorithm~\ref{alg:pipeline} summarises the offline RPAF training procedure
and online PSI inference. The teacher and privileged rationale are used only
during training; deployment requires only the answer-first student.

\begin{algorithm}[t]
\caption{RPAF Training and Prefill-Softmax Inference}
\label{alg:pipeline}
\begin{algorithmic}[1]

\Statex \textbf{Offline RPAF training:}
\State \textbf{Input:}
training set
$\mathcal{D}=\{(x_i,y_i,r_i)\}_{i=1}^{N}$;
class-token mapping $\nu$;
frozen teacher $f_{\theta_T}$;
trainable student $f_\theta$

\For{$i=1,\ldots,N$}

    \State
    $\widetilde{x}^{\,T}_i
    \gets
    \pi(x_i)
    \Vert
    \alpha_{\mathrm{model}}
    \Vert
    \phi(\texttt{"Reasoning: "})
    \Vert
    \phi(r_i)
    \Vert
    \phi(\texttt{"\textbackslash nAnswer:"})$

    \State
    $\bm{\ell}^{T}_i
    \gets
    f_{\theta_T}
    (\widetilde{x}^{\,T}_i)[-1,:]$

    \For{$c=1,\ldots,C$}
        \State
        $z^T_{i,c}
        \gets
        \bm{\ell}^{T}_{i,\nu(y_c)}$
    \EndFor

    \State
    $\textcolor{black}{p_i^T}
    \gets
    \softmax
    ([z^T_{i,1},\ldots,z^T_{i,C}])$

    \State
    $g_i
    \gets
    \ind{
        \argmax_{y_c\in\Yspace}
        \textcolor{black}{p_i^T(y_c)}
        =
        y_i
    }$

    \State
    $\widetilde{x}^{\,S}_i
    \gets
    \pi(x_i)
    \Vert
    \alpha_{\mathrm{model}}
    \Vert
    \phi(\texttt{"Answer:"})$

    \State
    $\bm{\ell}^{S}_i
    \gets
    f_\theta
    (\widetilde{x}^{\,S}_i)[-1,:]$

    \For{$c=1,\ldots,C$}
        \State
        $z^S_{i,c}
        \gets
        \bm{\ell}^{S}_{i,\nu(y_c)}$
    \EndFor

    \State
    $\textcolor{black}{p_i^S}
    \gets
    \softmax
    ([z^S_{i,1},\ldots,z^S_{i,C}])$

    \State
    Construct the answer-first target
    $\psi_{\mathrm{AF}}(y_i,r_i)$

\EndFor

\State $\displaystyle
\theta \leftarrow
\arg\min_{\theta}
\left[
\mathcal{L}_{\mathrm{AF\text{-}SFT}}
+
\beta
\frac{
\sum_{i=1}^{N}
g_i
D_{\mathrm{KL}}
\left(
p_i^T \,\|\, p_i^S
\right)
}{
\max\left(1,\sum_{i=1}^{N}g_i\right)
}
\right]$

\State \Return $\theta$

\Statex
\Statex \textbf{Online PSI inference:}
\State \textbf{Input:}
test example $x$;
class-token mapping $\nu$

\State
$\widetilde{x}
\gets
\pi(x)
\Vert
\alpha_{\mathrm{model}}
\Vert
\phi(\texttt{"Answer:"})$

\State
$\bm{\ell}
\gets
f_\theta(\widetilde{x})[-1,:]$
\Comment{single prefill}

\For{$c=1,\ldots,C$}
    \State
    $z_c
    \gets
    \bm{\ell}_{\nu(y_c)}$
\EndFor

\State
$p
\gets
\softmax([z_1,\ldots,z_C])$

\State
$\widehat{y}
\gets
\argmax_{y_c\in\Yspace}p(y_c)$

\State
$c
\gets
\max_{y_c\in\Yspace}p(y_c)$

\State
\Return $(\widehat{y},c)$
\Comment{zero autoregressive decode}

\end{algorithmic}
\end{algorithm}

\begin{table*}[t]
\centering

\resizebox{\textwidth}{!}{
\begin{tabular}{lccccccccc}
\toprule
\textbf{Method} &
\textbf{AB} &
\textbf{AG} &
\textbf{DA} &
\textbf{DS} &
\textbf{IM} &
\textbf{IT} &
\textbf{TT} &
\textbf{WA} &
\textbf{Mean} \\
\midrule

Traditional Teacher
& 96.074
& 91.684
& 99.056
& 96.849
& 99.256
& 86.708
& 92.543
& 91.195
& 94.170
\\

Answer-only SFT
& 95.260
& 92.857
& \textbf{99.370}
& 97.495
& \underline{99.382}
& 87.366
& \underline{92.898}
& 92.903
& 94.691
\\

Answer-first SFT
& 94.907
& 88.000
& \underline{99.368}
& 97.332
& 99.007
& 86.938
& 92.070
& 91.694
& 93.665
\\

\rowcolor{blue!10}
\textbf{RPAF Decode (Ours)}
& \underline{96.347}
& 92.662
& \textbf{99.370}
& \underline{97.561}
& 99.379
& \textbf{88.344}
& 92.720
& \underline{93.464}
& \underline{94.981}
\\

\rowcolor{blue!10}
\textbf{RPAF PSI (Ours)}
& \underline{96.347}
& 92.693
& \textbf{99.370}
& 97.458
& 99.379
& \textbf{88.344}
& 92.720
& 93.160
& 94.934
\\

\midrule

GPT-5.6
& \textbf{97.011}
& \textbf{97.083}
& 99.058
& 96.888
& 98.893
& 86.000
& 91.082
& \textbf{97.764}
& \textbf{95.472}
\\

AttendEM-DeBERTa (clean-room)$^{\dagger}$
& 94.945
& \underline{92.897}
& 99.298
& \textbf{97.850}
& \textbf{99.505}
& 86.756
& 92.753
& 93.178
& 94.648
\\

LEMONADE-local (corrected)$^{\dagger}$
& 93.473
& 91.315
& 98.887
& 97.013
& 99.098
& 87.069
& 92.270
& 93.456
& 94.073
\\

Flan-T5-BL (label-only control)$^{\ddagger}$
& 93.210
& 80.339
& 99.227
& 97.291
& 98.758
& 85.830
& 91.615
& 92.461
& 92.341
\\

Ditto
& 90.708
& 81.679
& \textbf{99.370}
& 95.732
& 98.511
& 87.169
& 92.664
& 91.536
& 92.171
\\

Sudowoodo
& 93.933
& 88.211
& 99.160
& 96.963
& 99.257
& \underline{87.631}
& 91.650
& 91.925
& 93.591
\\

HierGAT
& 88.546
& 88.391
& 98.542
& 96.727
& 97.691
& 87.526
& \textbf{93.173}
& 90.735
& 92.666
\\

PromptEM
& 88.503
& 75.274
& 98.542
& 97.236
& 98.160
& 84.979
& 90.485
& 89.571
& 90.344
\\

DeepMatcher
& 44.844
& 51.020
& 93.252
& 75.145
& 74.595
& 63.536
& 72.034
& 38.078
& 64.063
\\

ZeroER-inductive
& 14.394
& 46.111
& 98.532
& 77.444
& 0.988
& 85.371
& 69.169
& 40.000
& 54.001
\\

\bottomrule
\end{tabular}
}
\caption{
Positive-class F1 comparison across eight entity-matching benchmarks.
AB = Abt--Buy, AG = Amazon--Google, DA = DBLP--ACM,
DS = DBLP--Scholar, IM = IMDb--TMDb, IT = IMDb--TVDb,
TT = TMDb--TVDb, and WA = Walmart--Amazon.
Mean is the unweighted mean of the eight dataset-level F1 values.
All values are percentages.
AttendEM-DeBERTa and LEMONADE-local are three-seed means under their
paper-faithful per-dataset training protocols; their population standard
deviations in Mean Dataset F1 are 0.090 and 0.186 percentage points,
respectively.
Flan-T5-BL reports the mean over three seeds (42, 43, and 44),
with a Mean Dataset F1 of $92.341 \pm 0.202$,
where the uncertainty denotes the sample standard deviation.
$^{\dagger}$ denotes a method that trains one separately selected model per
dataset.
$^{\ddagger}$ denotes a single-global-model baseline.
\textbf{Bold} denotes the best result and
\underline{underline} denotes the second-best result in each column.
Blue rows denote our RPAF methods.
}
\label{tab:em-quality}

\end{table*}

%% file: text/4_experiments.tex
\section{Experiment}

\subsection{RQ1: How Does RPAF Compare with Existing Methods in Decision Quality?}
 \label{sec:rq1-quality}

 Our first research question investigates whether removing explicit
reasoning generation from the inference path compromises decision
quality. We compare RPAF with conventional reasoning supervision,
answer first training, specialized decision models, and a frontier
language model. We use entity matching as a representative binary
decision task in which the model determines whether two given
records refer to the same entity. This setting provides a
well defined decision space and enables systematic comparison
with a broad range of existing learning paradigms.
 
 \paragraph{Datasets and Setups.}
 We use eight public clean--clean entity-matching benchmarks: Abt--Buy (AB),
 Amazon--Google (AG), DBLP--ACM (DA), DBLP--Scholar (DS), IMDb--TMDb (IM),
 IMDb--TVDb (IT), TMDb--TVDb (TT), and Walmart--Amazon (WA). These benchmarks
 cover products, scholarly publications, and movies, and have been widely used
 in prior entity-matching studies~\citep{mudgal2018deepmatcher,li2020ditto}.
 The original data are distributed through the pyJedAI benchmark
 collection.\footnote{\url{https://github.com/AI-team-UoA/pyJedAI}}
 
 A naive dataset-wise random split is unsafe because several benchmarks reuse
 records from the same source tables. We therefore canonicalize shared records
 across all eight datasets, join gold links into global connected components,
 and assign each component to exactly one split. This produces
 32{,}340 training pairs, 4{,}744 validation pairs, and 9{,}712 test pairs,
 with approximately 25\% positive and 75\% negative pairs in each split.
 The resulting split has zero cross-split overlap in exact entity identifiers,
 content-identical entities, ordered pairs, and unordered or reversed pairs.
 All rationale generation, pseudo-labeling, self-supervised pretraining,
 vocabulary construction, threshold tuning, and checkpoint selection are
 restricted to the training and validation partitions; the test set is used
 only for the final evaluation.
 
 \paragraph{Evaluation metrics.}
 For each benchmark, we report positive-class precision, recall, and F1, using
 ``same entity'' as the positive class. The main comparison in
 Table~\ref{tab:em-quality} reports per-dataset F1 and the unweighted mean over
 the eight datasets,
 \begin{equation}
     \mathrm{Mean\text{-}F1}
     = \frac{1}{8}\sum_{d=1}^{8}\mathrm{F1}_{d}.
 \end{equation}
 The unweighted mean prevents the larger publication and movie datasets from
 dominating the overall result. All methods are evaluated on exactly the same
 9{,}712 test pair identifiers. For supervised methods, model selection and
 classification-threshold selection use validation data only.

In addition to the unweighted mean across benchmarks,
we report pooled positive-class F1 over all test pairs.
Let $TP_d$, $FP_d$, and $FN_d$ denote the true positives,
false positives, and false negatives for dataset $d$,
with ``same entity'' as the positive class.
The pooled positive-class F1 is defined as
\begin{equation}
\mathrm{Pooled\text{-}F1}
=
\frac{2\sum_{d=1}^{8}TP_d}
{2\sum_{d=1}^{8}TP_d+
 \sum_{d=1}^{8}FP_d+
 \sum_{d=1}^{8}FN_d}.
\end{equation}
Unlike Mean-F1, which weights all datasets equally,
Pooled-F1 aggregates predictions across all 9,712
test pairs (Harmonic Mean) and therefore reflects their combined
sample distribution.

 \paragraph{Baselines.}
 We compare RPAF against three groups of baselines.
 
\ding{172} \emph{Output-order and supervision controls.}
 The \textbf{Traditional Teacher} is the reasoning-first model used to provide
 privileged supervision: it generates a rationale before predicting the label.
 \textbf{Answer-only SFT} predicts only the class label and therefore measures
 whether rationale supervision is needed at all. \textbf{Answer-first SFT}
 uses the same answer-then-rationale output format as the RPAF student but is
 trained with ordinary supervised fine-tuning, without the reasoning-privileged
 KL term. Together, these controls isolate the effects of output order,
 rationale supervision, and reasoning-privileged distillation.
 
\ding{173} \emph{Established entity-matching systems.}
 \textbf{DeepMatcher} is a non-transformer neural baseline based on recurrent
 record encoders and cross-record attention~\citep{mudgal2018deepmatcher}.
 \textbf{Ditto} fine-tunes a pretrained transformer separately for each entity-
 matching dataset~\citep{li2020ditto}. \textbf{ZeroER} represents an unsupervised
 probabilistic approach that resolves entities without labeled examples
 ~\citep{wu2020zeroer}. \textbf{PromptEM} is a low-resource prompt-based method;
 we follow its semi-supervised setting using 10\% of the V2 training pairs as
 labeled examples and the remaining training pairs as the unlabeled
 pseudo-label pool~\citep{wang2022promptem}. \textbf{HierGAT} augments a
 pretrained language model with hierarchical attribute- and entity-level graph
 attention~\citep{yao2022hiergat}. \textbf{Sudowoodo} performs contrastive
self-supervised pretraining on training-side entities before supervised
matching fine-tuning~\citep{wang2023sudowoodo}.
\textbf{Flan-T5-BL} follows the label-only baseline of~\citet{wadhwa2024learning}, formulating entity matching
as a text-to-text prediction task without rationale supervision.
 
\ding{174} \emph{Frontier-model reference.}
 We additionally evaluate \textbf{GPT-5.6} as a strong hosted frontier-model
 reference. It receives the same two records and matching instruction, with no
 gold label or rationale included in the prompt. This comparison is intended to
 measure the remaining quality gap between a deployable 1B model and a much
 larger proprietary model, rather than to provide a compute-matched baseline.
 The exact API snapshot, prompt, raw responses, and recovery history are fixed
 in the reproducibility artifact.

All baselines use officially released implementations or adaptations
that preserve their original training protocols. Transformer models
are initialized from pretrained backbones without prior fine tuning
on the evaluated benchmarks. All methods follow the same fixed data
partitions, with training, threshold tuning, and checkpoint selection
conducted without access to the test set. We preserve the intended
supervision regime of each baseline to ensure a fair comparison. For AttendEM, we construct an independent reproduction following its
published architecture and training protocol. For LEMONADE, we adapt
the released implementation and correct evaluation issues related to
counterfactual embeddings, checkpoint selection, and threshold tuning.
Both methods retain their original training protocol for individual
datasets and are evaluated across three random seeds.
 \paragraph{RPAF training setup.}
 The reasoning-first teacher, Answer-only SFT, Answer-first SFT, and RPAF
 student all start from Gemma-3-1B-it and use the same LoRA configuration:
 rank 256, scaling parameter 512, dropout 0.05, learning rate $10^{-4}$,
 3\% warmup, maximum sequence length 1{,}024, and seed 42. Training uses eight
 MI300X GPUs, a per-GPU batch size of 4, gradient accumulation of 4, and an
 effective batch size of 128. Prompt tokens are excluded from the language-
 model loss. The teacher is validation-selected at epoch 4 (step 1{,}012), and
 the RPAF student is validation-selected at epoch 5 (step 1{,}265). RPAF uses
 $\beta=1.0$ for correctness-gated KL distillation over the two task-label
 logits. The matched Answer-only and Answer-first controls are evaluated at
 epoch 4 (step 1{,}012). Checkpoint selection maximizes validation macro-F1;
 near-ties within 0.005 are resolved by validation loss, followed by micro-F1
 and parse-error count. No test result is used for checkpoint selection.
 
 We report the RPAF student through two inference interfaces.
 \textbf{RPAF Decode} performs ordinary greedy answer-first generation, whereas
 \textbf{RPAF PSI} reads the restricted softmax over the two label tokens at
 the answer position without generating an output token. Since both interfaces
 use the same trained student, their comparison isolates the effect of replacing
 decoding with PSI.
 
 \paragraph{Results.}
 Table~\ref{tab:em-quality} shows that GPT-5.6 obtains the highest overall mean
 F1 (95.472), while RPAF Decode ranks second overall and first among locally
 deployable models (94.981), only 0.491 percentage points behind the frontier
 model. RPAF PSI reaches 94.934 mean F1, a reduction of only 0.047 points from
 full answer-first decoding despite generating no output token. RPAF Decode outperforms AttendEM-DeBERTa, LEMONADE-local,
Sudowoodo, Flan-T5-BL, HierGAT, and Ditto in Mean F1. RPAF PSI also achieves higher Mean F1 than all evaluated locally deployable baselines while eliminating autoregressive decoding. Both RPAF variants improve over the
reasoning-first teacher and Answer-first SFT.
 
Although Answer-only SFT provides a strong baseline for entity
matching, RPAF achieves higher overall Mean Dataset F1 while
preserving the ability to generate rationales on demand.
RPAF Decode achieves the best or tied best F1 on DA and IT,
and ranks among the top two methods on five of the eight datasets.
More importantly, RQ6 demonstrates that the benefit of reasoning
privileged supervision becomes more pronounced on logic intensive
tasks, where RPAF outperforms Answer-only SFT by 8.84 percentage
points on LogiQA 2.0 under the same direct decision interface.
Taken together, these results highlight the ability of RPAF to
improve decision quality through privileged reasoning supervision
while enabling efficient inference without autoregressive decoding.

 \subsection{RQ2: How Much Throughput Does Zero-Decode Inference Provide?}
\label{sec:rq2-throughput}

RQ1 shows that RPAF preserves strong decision quality. We next
investigate whether removing explicit reasoning generation from the
critical inference path provides a meaningful computational benefit:
\emph{How much inference throughput does PSI gain by eliminating
autoregressive decoding under identical hardware, model architecture,
inputs, numerical precision, and batch size?}
The central controlled comparison is between RPAF Decode and RPAF PSI.
Both use the same RPAF checkpoint selected on the validation set and
differ only in whether the decision is obtained through autoregressive
generation or directly from the task label logits at the answer position.

\paragraph{Compared methods.}
We benchmark the five Gemma-3-1B variants introduced in RQ1:
Traditional Teacher Decode, Answer-only SFT Decode, Answer-first
SFT Decode, RPAF Decode, and RPAF PSI. We exclude hosted GPT
inference and specialized architectures such as Ditto and HierGAT
to maintain a controlled comparison of inference efficiency under
the same backbone and hardware conditions.

\paragraph{Experimental setup.}
All five methods are executed sequentially on the same AMD MI300X
instance. We use BF16 without quantization, speculative decoding,
or specialized inference engines. The benchmark consists of a
fixed subset of 256 test queries, with 32 queries sampled from each
of the eight entity matching datasets while preserving the 25\%
positive and 75\% negative label distribution. Every method uses
exactly the same queries and input order.

We evaluate batch sizes $B\in\{1,8,16,32,64,128\}$.
Inputs are tokenized once before timing. Model loading, adapter
merging, file I/O, and initial tokenization are excluded, while
host to device transfer, model execution, KV cache operations,
and autoregressive decoding are included. Each configuration
is preceded by ten warmup batches and measured over three
complete runs. We call \texttt{torch.cuda.synchronize()} at the
timing boundaries and report the mean and standard deviation
across the three runs. Methods using autoregressive decoding
perform greedy generation with natural EOS termination and a
maximum of 192 new tokens. PSI generates zero output tokens.
Peak memory is measured as the maximum allocated GPU memory
across the evaluated batch sizes.

\begin{figure*}[t]
    \centering
    \includegraphics[width=\textwidth]{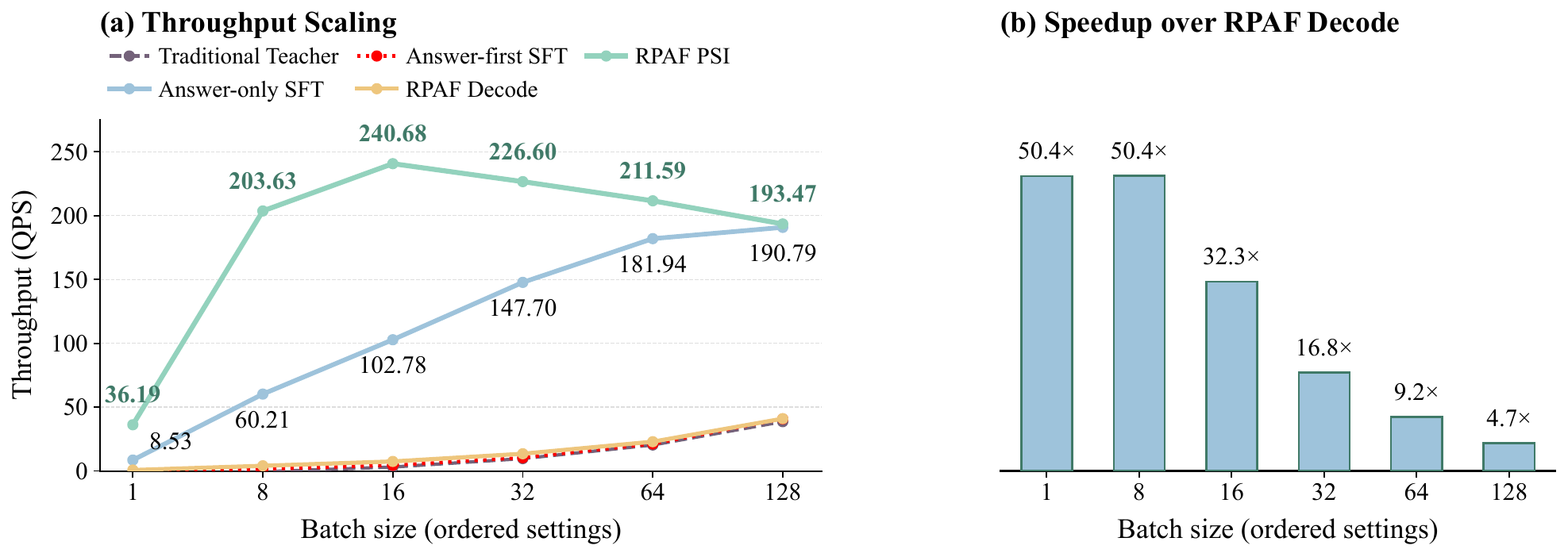}
    \caption{
    Inference throughput and relative speedup across different
    batch sizes on a single AMD MI300X GPU.
    \textbf{(a)} Throughput scaling of five inference methods
    using the same Gemma-3-1B backbone and identical evaluation
    inputs. Each point represents the mean throughput over
    three runs, with error bars indicating one standard deviation.
    RPAF PSI achieves the highest throughput at every evaluated
    batch size and reaches a peak of 240.68 QPS at batch size 16.
    \textbf{(b)} Relative speedup of RPAF PSI over ordinary
    RPAF decoding using the same trained checkpoint.
    The throughput advantage is particularly pronounced at small
    batch sizes, reaching approximately $50.4\times$ at batch
    sizes 1 and 8, while remaining substantial at larger batch
    sizes. These results highlight the efficiency benefits of
    removing explicit token generation from the decision path.
    }
    \label{fig:rq2-throughput}
\end{figure*}

For a benchmark containing $N$ queries and measured inference
time $T$, we define throughput as
\begin{equation}
    \mathrm{QPS} = \frac{N}{T}.
\end{equation}
At each batch size, the relative speedup of PSI over ordinary
RPAF decoding is defined as
\begin{equation}
    \mathrm{Speedup}(B)
    =
    \frac{\mathrm{QPS}(\mathrm{RPAF\ PSI},B)}
         {\mathrm{QPS}(\mathrm{RPAF\ Decode},B)}.
\end{equation}
All throughput values reported in
Figure~\ref{fig:rq2-throughput} are directly measured rather
than extrapolated from smaller batch configurations.

\paragraph{Throughput scaling.}
As shown in Figure~\ref{fig:rq2-throughput}(a), RPAF PSI achieves
the highest throughput at every evaluated batch size.
In the online setting ($B=1$), PSI processes 36.188 queries
per second, compared with 0.718 QPS for ordinary RPAF Decode,
yielding a $50.38\times$ speedup.
Figure~\ref{fig:rq2-throughput}(b) further shows that the
speedup remains $50.42\times$ at $B=8$ and $32.34\times$
at $B=16$. At larger batch sizes, autoregressive decoding
benefits increasingly from parallel execution, but PSI still
outperforms RPAF Decode by $16.83\times$, $9.24\times$,
and $4.72\times$ at $B=32$, $64$, and $128$, respectively.

Compared with Answer-only SFT Decode, which already minimizes
output length, RPAF PSI achieves approximately $4.24\times$
higher throughput at batch size 1 and $1.53\times$ at batch
size 32. At batch size 128, their throughput becomes comparable.
These results indicate that the relative advantage of PSI is
particularly pronounced when batching opportunities are limited.
This makes RPAF a promising candidate for latency sensitive
applications and decision tasks on edge devices, although
evaluation on resource constrained hardware remains necessary.

\paragraph{Computational and memory overhead.}
RPAF PSI reaches its maximum measured throughput at $B=16$,
with 240.680 QPS. Beyond this point, throughput gradually
decreases to 193.471 QPS at $B=128$.
This behavior suggests that the current prefill implementation
becomes increasingly constrained by computational and memory
overhead at larger batch sizes. In particular, padding and
the materialization of logits across all input positions and
vocabulary tokens may introduce unnecessary overhead.

Consistent with this interpretation, PSI reaches a peak
allocated GPU memory of 47.58 GiB at $B=128$, whereas all
methods using autoregressive decoding remain at or below
8.86 GiB. The current implementation therefore favors
moderate batch sizes.
A more efficient output projection could compute logits only
at the final valid input position and restrict the projection
to the predefined task label vocabulary. Such an optimization
could reduce both memory traffic and unnecessary output
computation, potentially improving throughput scalability.
Further profiling is required to quantify the contributions
of these individual bottlenecks.

\paragraph{Single query latency.}
The measurements at batch size 1 reinforce the throughput
results. RPAF PSI achieves a median latency of 27.50 ms
and a 95th percentile latency of 29.33 ms.
In contrast, RPAF Decode requires 1{,}307.52 ms at the median
and 1{,}787.66 ms at the 95th percentile.
Thus, PSI improves not only aggregate throughput but also
individual query response time.

Traditional Teacher Decode and Answer-first SFT Decode
exhibit similarly high latency because both generate
approximately 45 output tokens per query.
Answer-only SFT is substantially faster because it generates
only three tokens, but it still executes an autoregressive
decoding loop and represents a different trained model rather
than an alternative inference interface for the same RPAF
checkpoint.

\paragraph{Answer to RQ2.}
Taken together with RQ1, these results demonstrate the
effectiveness of RPAF in balancing decision quality and
inference efficiency. RPAF PSI reduces Mean Dataset F1 by
only 0.047 percentage points relative to RPAF Decode
(94.934 versus 94.981), while generating zero output tokens
and improving throughput by $16.83\times$ at batch size 32
and $50.38\times$ at batch size 1.
The benefit of RPAF therefore extends beyond reordering
the answer and rationale. By exposing the decision directly
through the output probability distribution, RPAF enables
efficient inference without autoregressive generation,
while preserving the option to generate a rationale when
needed.
 
 \subsection{RQ3: Ablation Study}
 \label{sec:rq3-ablation}
 
 \paragraph{Research question.}
 RQ1 establishes the quality of RPAF relative to existing entity-matching
 systems, while RQ2 quantifies the throughput benefit of PSI. Our third
 research question examines which design choices are responsible for these
 results:
 \emph{How do output ordering, rationale supervision, reasoning-privileged
 distillation, and zero-decode inference each affect decision quality?}
  \paragraph{Ablation variants.}
We evaluate the five variants introduced in RQ1 under the
same backbone and data partitions. The ablation examines
four design choices: output ordering, rationale supervision,
reasoning-privileged distillation, and the inference interface.
RPAF Decode and RPAF PSI share the same trained checkpoint,
allowing us to isolate the effect of PSI.
\paragraph{Controlled setup.}

 To control training duration, the Traditional Teacher, Answer-only SFT, and
 Answer-first SFT variants are evaluated at epoch 4 (step 1{,}012). The RPAF
 checkpoint is selected using validation data within the same first-five-epoch
 budget and occurs at epoch 5 (step 1{,}265). All variants use the same LoRA
 rank, optimizer settings, maximum sequence length, seed, and training pairs.
 Checkpoint selection uses validation metrics only, and all results are
 reported on the same 9{,}712 held-out test pairs. 
 
 We report macro-F1 as the unweighted mean of the eight dataset-level F1 scores
 and micro-F1 over all test pairs. The column $\Delta$ Macro is measured relative
 to ordinary Answer-first SFT, which isolates the gain obtained beyond merely
 moving the answer before the rationale. Generated tokens are averaged over the
 complete test set.

 \begin{table*}[t]
 \centering
 \small
 \setlength{\tabcolsep}{5pt}
 \caption{Ablation of output order, rationale supervision, reasoning-privileged
 distillation, and PSI on the leakage-free V2 benchmark. $R$ denotes the
 rationale and $A$ denotes the answer. $\Delta$ Macro is relative to ordinary
 Answer-first SFT. Bold and underline denote the best and second-best quality,
 respectively.}
 \label{tab:rq3-ablation}
 \resizebox{0.95\textwidth}{!}{
 \begin{tabular}{lcccrrrr}
 \toprule
 Method
 & Training target
 & Privileged KD
 & Decision interface
 & Macro-F1
 & Micro-F1
 & $\Delta$ Macro
 & Tokens/query \\
 \midrule
 Traditional Teacher
 & $R\!\rightarrow\!A$
 & No
 & Decode
 & 94.170
 & 95.269
 & $+0.506$
 & 44.559 \\
 
 Answer-only SFT
 & $A$
 & No
 & Decode
 & 94.691
 & 95.786
 & $+1.027$
 & 3.000 \\
 
 Answer-first SFT
 & $A\!\rightarrow\!R$
 & No
 & Decode
 & 93.665
 & 95.021
 & $0.000$
 & 44.158 \\
 
 RPAF Decode
 & $A\!\rightarrow\!R$
 & Yes
 & Decode
 & $\mathbf{94.981}$
 & $\mathbf{95.945}$
 & $\mathbf{+1.316}$
 & 45.586 \\
 
 RPAF PSI
 & $A\!\rightarrow\!R$
 & Yes
 & PSI
 & $\underline{94.934}$
 & $\underline{95.908}$
 & $+1.269$
 & $\mathbf{0.000}$ \\
 \bottomrule
 \end{tabular}}
 \end{table*}
 
 \paragraph{Effect of moving the answer before reasoning.}
 Naively changing the output order from reasoning-first to answer-first reduces
 macro-F1 from 94.170 to 93.665, a decrease of 0.506 percentage points, and
 reduces micro-F1 by 0.248 points. This result supports the motivation for RPAF:
 although answer-first prediction exposes the decision earlier, ordinary SFT
 cannot fully recover the decision signal available to a teacher that predicts
 after observing its rationale.
 
 \paragraph{Effect of removing rationale supervision.}
 The Answer-only variant is a strong control, reaching 94.691 macro-F1 and
 95.786 micro-F1. It outperforms ordinary Answer-first SFT by 1.027 macro-F1
 points while generating only three tokens per query. This shows that adding a
 post-answer rationale does not by itself improve the decision boundary; in
 fact, the longer generative target can make ordinary answer-first training
 harder. Consequently, RPAF's gain should not be attributed merely to retaining
 a rationale in the output. The rationale is useful when it acts as privileged
 teacher information during training, rather than simply as additional tokens
 for the student to generate.
 
 \paragraph{Effect of reasoning-privileged distillation.}
 Adding the correctness-gated privileged KL term to Answer-first SFT increases
 macro-F1 from 93.665 to 94.981 and micro-F1 from 95.021 to 95.945. The gains of
 1.316 macro points and 0.924 micro points constitute the largest controlled
 improvement in the ablation and identify reasoning-privileged distillation as
 the key quality component of RPAF. RPAF Decode also exceeds the reasoning-first
 teacher by 0.811 macro points and the strong Answer-only control by 0.290
 points.
 
 The improvement over ordinary Answer-first SFT is consistent across all eight
 datasets. The largest gains occur on Amazon--Google ($+4.662$ points),
 Walmart--Amazon ($+1.770$), Abt--Buy ($+1.440$), and IMDb--TVDb
 ($+1.406$). Even on DBLP--ACM, where all strong models are close to saturation,
 RPAF does not reduce F1. This consistency indicates that the teacher signal is
 not improving only one domain or one favorable dataset.
 
 \paragraph{Effect of replacing decoding with PSI.}
 Switching from RPAF Decode to RPAF PSI changes neither the trained model nor
 the task-label distribution. It only changes how the decision is read at
 inference time. PSI reduces macro-F1 by 0.047 points and micro-F1 by 0.037
 points, while reducing generated tokens from 45.586 to zero. The two interfaces
 agree on 99.959\% of the 9{,}712 test predictions; Decode is uniquely correct
 on three pairs and PSI is uniquely correct on one pair. Dataset-level F1 is
 identical on five of the eight benchmarks, with only small differences on
 Amazon--Google, DBLP--Scholar, and Walmart--Amazon.
 
 This near-equivalence confirms that PSI is primarily an inference-interface
 optimization rather than a separate quality-enhancement component. The quality
 gain comes from RPAF training, while PSI exposes that learned decision through
 a zero-decode path. Together with the throughput results in
 Figure~\ref{fig:rq2-throughput}, this yields a clean decomposition: privileged
 distillation recovers and improves answer-first quality, and PSI converts the
 resulting answer position into a high-throughput decision interface.
 
 \paragraph{Answer to RQ3.}
 The ablation identifies two distinct contributions. First, naive answer-first
 SFT loses quality relative to both the reasoning-first teacher and the
 Answer-only control, whereas correctness-gated reasoning-privileged
 distillation recovers this loss and produces the strongest local model.
 Second, PSI preserves nearly all of the resulting quality while eliminating
 all generated tokens. Thus, RPAF's quality improvement is attributable to the
 privileged teacher signal, while its inference improvement is attributable to
 the answer-first decision position and the PSI interface.

 \begin{table*}[t]
 \centering
 \small
 \setlength{\tabcolsep}{4pt}
 \caption{Dataset-level ablation results on the leakage-free V2 test set.
 All values are positive-class F1 (\%), where ``same entity'' is the positive
 class. AB = Abt--Buy, AG = Amazon--Google, DA = DBLP--ACM,
 DS = DBLP--Scholar, IM = IMDb--TMDb, IT = IMDb--TVDb,
 TT = TMDb--TVDb, and WA = Walmart--Amazon. Mean is the unweighted
 average of the eight dataset-level F1 values. Bold and underline denote the
 best and second-best result in each column, respectively.}
 \label{tab:rq3-ablation-dataset}
 \resizebox{\textwidth}{!}{%
 \begin{tabular}{lrrrrrrrrrr}
 \toprule
 Method
 & AB
 & AG
 & DA
 & DS
 & IM
 & IT
 & TT
 & WA
 & Mean
 & Micro-F1 \\
 \midrule
 Traditional Teacher
 & $\underline{96.074}$
 & 91.684
 & 99.056
 & 96.849
 & 99.256
 & 86.708
 & 92.543
 & 91.195
 & 94.170
 & 95.269 \\
 
 Answer-only SFT
 & 95.260
 & $\mathbf{92.857}$
 & $\mathbf{99.370}$
 & $\underline{97.495}$
 & $\mathbf{99.382}$
 & $\underline{87.366}$
 & $\mathbf{92.898}$
 & 92.903
 & 94.691
 & 95.786 \\
 
 Answer-first SFT
 & 94.907
 & 88.000
 & $\underline{99.368}$
 & 97.332
 & 99.007
 & 86.938
 & 92.070
 & 91.694
 & 93.665
 & 95.021 \\
 
 RPAF Decode
 & $\mathbf{96.347}$
 & 92.662
 & $\mathbf{99.370}$
 & $\mathbf{97.561}$
 & $\underline{99.379}$
 & $\mathbf{88.344}$
 & $\underline{92.720}$
 & $\mathbf{93.464}$
 & $\mathbf{94.981}$
 & $\mathbf{95.945}$ \\
 
 RPAF PSI
 & $\mathbf{96.347}$
 & $\underline{92.693}$
 & $\mathbf{99.370}$
 & 97.458
 & $\underline{99.379}$
 & $\mathbf{88.344}$
 & $\underline{92.720}$
 & $\underline{93.160}$
 & $\underline{94.934}$
 & $\underline{95.908}$ \\
 \bottomrule
 \end{tabular}%
 }
 \end{table*}

  \begin{table}[t]
 \centering
 \small
 \caption{Aggregate ablation results over all 9{,}712 test pairs. Precision
 and recall use ``same entity'' as the positive class. Mean Dataset F1 is the
 unweighted mean over the eight benchmarks; Micro-F1 is computed after pooling
 all test pairs.}
 \label{tab:rq3-ablation-overall}
 \begin{tabular}{lrrrrr}
 \toprule
 Method
 & Precision
 & Recall
 & Mean F1
 & Micro-F1
 & Tokens/query \\
 \midrule
 Traditional Teacher
 & 93.186
 & $\underline{97.446}$
 & 94.170
 & 95.269
 & 44.559 \\
 
 Answer-only SFT
 & 94.258
 & 97.364
 & 94.691
 & 95.786
 & $\underline{3.000}$ \\
 
 Answer-first SFT
 & $\mathbf{94.942}$
 & 95.099
 & 93.665
 & 95.021
 & 44.158 \\
 
 RPAF Decode
 & $\underline{94.489}$
 & $\underline{97.446}$
 & $\mathbf{94.981}$
 & $\mathbf{95.945}$
 & 45.586 \\
 
 RPAF PSI
 & 94.378
 & $\mathbf{97.488}$
 & $\underline{94.934}$
 & $\underline{95.908}$
 & $\mathbf{0.000}$ \\
 \bottomrule
 \end{tabular}
 \end{table}

\subsection{RQ4: How Data-Efficient Is the RPAF Framework?}
 \label{sec:rq4_data_efficiency}
 
\paragraph{Motivation.}
RPAF learns not only from hard matching labels but also from the privileged
output distribution of a reasoning-capable teacher. This richer supervision
may allow the student to learn an effective matching function from fewer
labeled examples. We therefore investigate how the decision quality of RPAF
changes with the amount of labeled training data and compare its learning
behavior with alternative training approaches. The goal is to understand
whether reasoning privileged supervision enables the student to achieve
competitive decision quality with substantially fewer labeled examples.

 \paragraph{Experimental setup.}
 We construct six deterministic and nested subsets containing 1\%, 5\%, 10\%,
 25\%, 50\%, and 100\% of the leakage-free training partition. Sampling is
 stratified jointly by dataset and class label, producing 322, 1,616, 3,234,
 8,085, 16,170, and 32,340 labeled pairs, respectively. Because the subsets are
 nested, every pair included at a smaller fraction is also present at every
 larger fraction. All fractions use the same fixed validation set of 4,744
 pairs and the same fixed test set of 9,712 pairs drawn from eight entity
 matching datasets.
 
 Across fractions, we keep the model and optimization configuration fixed and
 vary only the number of labeled training pairs. Specifically, each RPAF model
 uses the same Gemma-3-1B student, selected reasoning-first Gemma teacher,
 answer-first student prompt, five training epochs, maximum sequence length of
 1,024, LoRA rank of 256, LoRA scaling factor of 512, dropout of 0.05, learning
 rate of $10^{-4}$, and RPAF coefficient $\beta=1.0$. We report positive-class
 F1 separately for each dataset and use their unweighted mean, denoted
 \emph{Mean Dataset F1}, as the principal metric. Every experiment was executed
 on MI300X.

 \begin{figure*}[t]
    \centering
    \includegraphics[width=\textwidth]{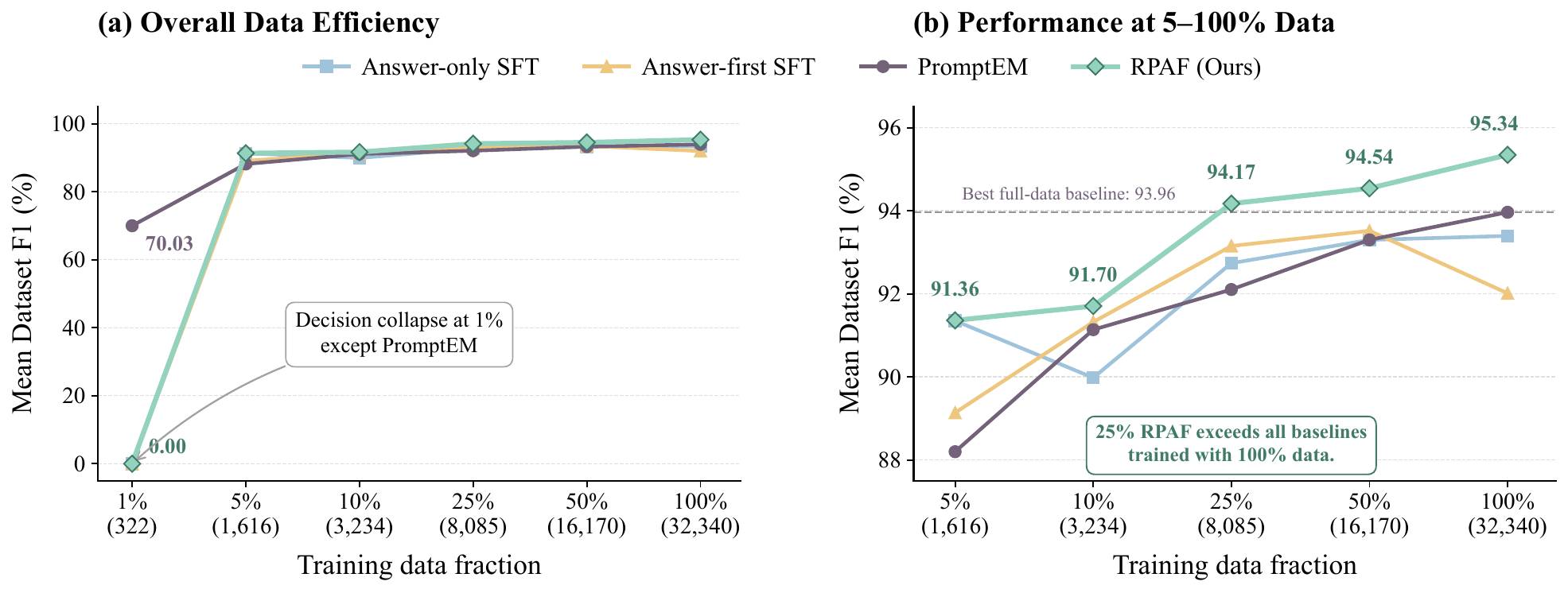}
    \caption{
    Data efficiency of RPAF and competing methods under different
    training data budgets.
    \textbf{(a)} Overall performance across all six training fractions,
    highlighting the collapse to zero positive-class F1 at 1\% data
    for all methods except PromptEM.
    \textbf{(b)} Detailed performance comparison from 5\% to 100\%
    training data. RPAF consistently achieves the highest observed F1
    in this range and exceeds all evaluated baselines trained with
    100\% data using only 25\% of the student training examples.
    The dashed line indicates the strongest baseline performance
    with 100\% training data.
    Numbers in parentheses denote the corresponding number of
    labeled training pairs.
    }
    \label{fig:rq4_data_efficiency}
\end{figure*}

\paragraph{Results.}
Figure~\ref{fig:rq4_data_efficiency} reveals three key findings.
First, as shown in Figure~\ref{fig:rq4_data_efficiency}(a),
RPAF collapses to majority class prediction when trained with
only 1\% of the data, indicating that privileged supervision
alone cannot prevent decision collapse under extremely limited
data and optimization budgets.

Second, Figure~\ref{fig:rq4_data_efficiency}(b) illustrates
rapid performance recovery followed by diminishing returns.
With only 25\% of the training data, RPAF recovers nearly 99\%
of its full-data F1, suggesting that most of its decision quality
can be achieved with substantially fewer student training examples.

Third, RPAF achieves the highest observed F1 among the evaluated
methods at every training fraction from 5\% to 100\%.
Notably, RPAF trained with only 25\% of the student training data
surpasses all evaluated baselines trained with the complete dataset.

\paragraph{Answer to RQ4.}
Reasoning privileged supervision improves student data efficiency,
allowing RPAF to achieve competitive decision quality with
substantially fewer training examples, although its effectiveness
remains limited under the evaluated extreme low resource setting.

\subsection{RQ5: How Strong Must the Privileged Teacher Be for RPAF?}
\label{sec:rq5_teacher_strength}

\paragraph{Motivation.}
RPAF relies on the reasoning-conditioned decision distribution
of a teacher rather than its generated output sequence.
An important question is whether effective privileged supervision
requires a large and highly capable teacher, or whether a smaller
model can provide comparable supervision given informative rationales.
We investigate this question across different teacher architectures
and through a controlled analysis of teacher strength within the
same backbone.

\paragraph{Experimental setup.}
We evaluate a task-specific Gemma-3-1B teacher and four larger
instruction-tuned teachers: Qwen2.5-72B-Instruct, GLM-4-32B-0414,
Llama-3.3-70B-Instruct, and GPT-OSS-120B.
All teachers receive identical inputs, reasoning-first prompts,
and reference rationales. Each teacher scores the continuations
\texttt{same} and \texttt{different} using sequence log probabilities.
The resulting distributions are temperature-calibrated on the
validation set and cached for student training.
\footnote{Minor performance variations across RQs might arise
from independently trained checkpoints under different
experimental settings.}

All Gemma-3-1B RPAF students share the same 32,340 training pairs,
4,744 validation pairs, and 9,712 test pairs, together with identical
training configurations: five epochs, LoRA rank 256, learning rate
$10^{-4}$, correctness-gated distillation with $\beta=1.0$,
and the same checkpoint selection procedure.
We evaluate teacher validation accuracy and negative log likelihood
(NLL), as well as downstream student Mean Dataset F1 and Micro F1.
The rationale is held fixed, allowing us to examine the teacher's
ability to interpret existing reasoning rather than generate it.

\begin{figure*}[h!]
    \centering
    \includegraphics[width=\textwidth]{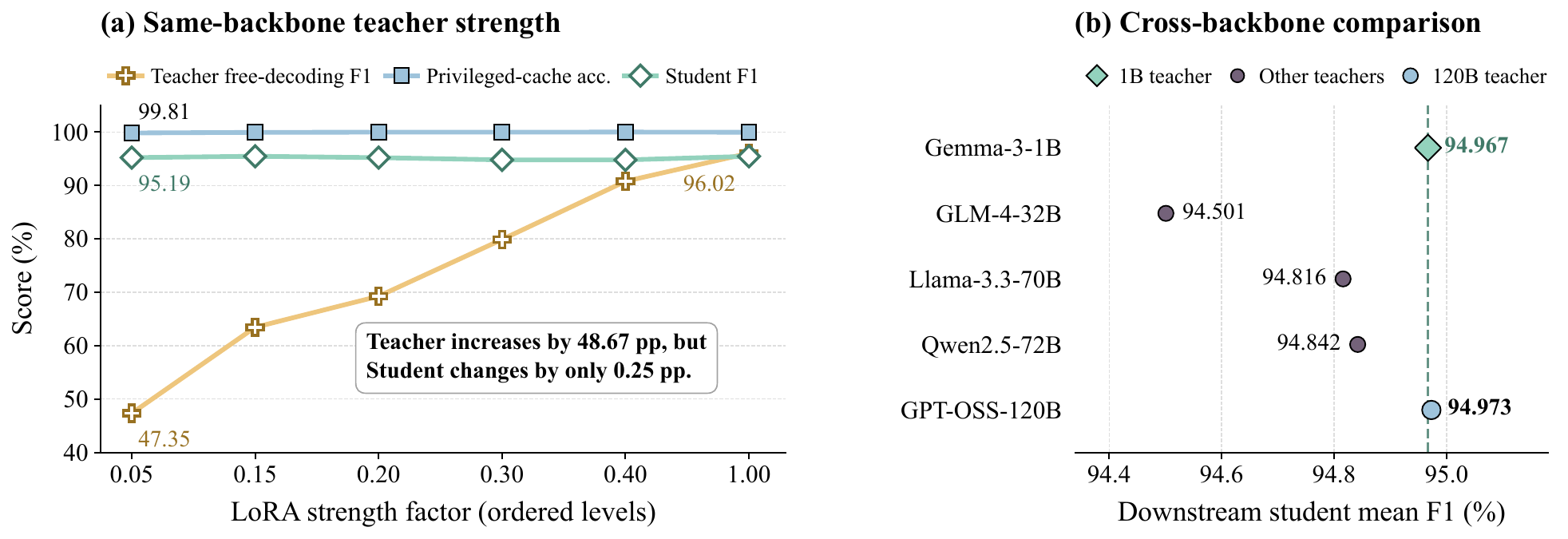}
    \caption{
    Effect of teacher capability on downstream RPAF performance.
    \textbf{(a)} Controlled teacher strength analysis within the
    Gemma-3-1B backbone. Despite substantial variation in teacher
    free-decoding F1, privileged cache accuracy and downstream
    student performance remain stable.
    \textbf{(b)} Comparison across teacher architectures and scales.
    A task-specific 1B teacher provides supervision comparable to
    substantially larger models.
    }
    \label{fig:rq5_teacher_strength}
\end{figure*}

\paragraph{Effect of teacher scale.}
Figure~\ref{fig:rq5_teacher_strength}(b) shows that downstream
student quality does not increase monotonically with teacher size.
The task-specific Gemma-3-1B teacher produces nearly identical
student performance to GPT-OSS-120B, while outperforming the
other three larger teachers in Mean Dataset F1.
The overall difference across the five resulting students
is less than half an F1 point.

Teacher validation accuracy and NLL also show limited association
with downstream student performance across the five teachers.
These observations suggest that task alignment can be more
important than teacher parameter count alone when constructing
privileged decision supervision.

\paragraph{Controlled analysis of teacher strength.}
To examine teacher capability independently of model architecture
and scale, we vary the magnitude of the same learned LoRA update
across six strength settings within the Gemma-3-1B backbone.
All other experimental conditions remain fixed.

We distinguish \emph{Free Decoding F1}, which measures the
teacher's performance when generating both the rationale and
the answer, from \emph{Privileged Cache Accuracy}, which measures
its decision accuracy when conditioned on a reference rationale.
Only the latter decision distribution is used for RPAF distillation.

As shown in Figure~\ref{fig:rq5_teacher_strength}(a), teacher
free-decoding F1 increases from approximately 47 to 96 as the
LoRA strength increases. Despite this substantial improvement,
the downstream student F1 varies by less than one percentage
point, while privileged cache accuracy remains above 99.8\%.
Notably, the strongest student is obtained from an intermediate
teacher rather than the strongest teacher under free decoding.

This separation suggests that generating reliable reasoning
and interpreting existing reasoning for decision supervision
require different capabilities. Given informative rationales,
even teachers with limited standalone generation performance
can provide reliable decision distributions.
The correctness gate further excludes teacher distributions
whose preferred class conflicts with the ground truth.

\begin{table*}[t]
\centering
\small
\setlength{\tabcolsep}{4.2pt}
\caption{Positive class F1 (\%) on individual datasets for RPAF
students trained with different privileged teachers.
Mean is the unweighted mean across the eight datasets.
Bold indicates the best result in each column, and underlining
indicates the second best result.
AB: Abt-Buy; AG: Amazon-Google; DA: DBLP-ACM;
DS: DBLP-Scholar; IM: IMDb-TMDb; IT: IMDb-TVDb;
TT: TMDb-TVDb; WA: Walmart-Amazon.}
\label{tab:rq5_teacher_strength_per_dataset}

\begin{tabular}{lrrrrrrrrr}
\toprule
Teacher used by RPAF
& AB & AG & DA & DS & IM & IT & TT & WA & Mean \\
\midrule

Fine tuned Gemma-3-1B
& \textbf{96.759}
& 92.505
& 98.841
& 97.009
& \underline{99.254}
& \textbf{88.477}
& 92.816
& \underline{94.079}
& \underline{94.967} \\

Qwen2.5-72B-Instruct
& 96.313
& \textbf{92.735}
& \textbf{99.368}
& 97.021
& \textbf{99.379}
& 87.917
& \textbf{93.436}
& 92.568
& 94.842 \\

GLM-4-32B-0414
& 95.833
& 91.304
& 99.156
& 97.118
& \textbf{99.379}
& 87.935
& \underline{93.282}
& 92.000
& 94.501 \\

Llama-3.3-70B-Instruct
& 96.313
& 92.505
& \underline{99.262}
& \textbf{97.441}
& \underline{99.254}
& 87.097
& 92.925
& 93.729
& 94.816 \\

GPT-OSS-120B
& \underline{96.347}
& \underline{92.537}
& 99.050
& \underline{97.343}
& \textbf{99.379}
& \underline{88.115}
& 92.898
& \textbf{94.118}
& \textbf{94.973} \\

\bottomrule
\end{tabular}
\end{table*}

\paragraph{Dataset-level analysis.}
Table~\ref{tab:rq5_teacher_strength_per_dataset} shows that no
teacher consistently dominates across matching domains.
While larger teachers provide advantages on particular datasets,
the task-specific 1B teacher achieves the best results on
Abt-Buy and IMDb-TVDb.
Teacher choice has a greater impact on Walmart-Amazon and
Amazon-Google than on domains such as IMDb-TMDb.
Nevertheless, the aggregate student performance remains
comparable across teacher architectures and scales.

\paragraph{Answer to RQ5.}
Within the evaluated setting, RPAF requires neither a frontier
teacher nor strong standalone reasoning generation.
Instead, the relevant teacher capability is reliable estimation
of the decision distribution conditioned on informative rationales.
This finding suggests that compact, task-specific models can
serve as effective privileged teachers, reducing the need for
large models during knowledge distillation.
\subsection{RQ6: How does RPAF Generalize to Multi-Class Decision Tasks?}
 \label{sec:rq6_multiclass}
 
 \paragraph{Motivation.}
 The preceding experiments primarily study binary entity matching, where the
 student chooses between two canonical labels. An important question is whether
 RPAF also applies when the decision requires distinguishing among more than
 two alternatives and transfers to tasks outside entity matching. We therefore
 evaluate RPAF on four-option question answering. This setting expands the
 privileged teacher distribution from two to four classes and tests whether the
 student can retain useful decision information without generating a rationale
 at inference time. We examine both prediction accuracy and inference
 efficiency, distinguishing the benefit of avoiding a full reasoning trace from
 the smaller overhead saved relative to single-token answer decoding.
 
 \paragraph{Experimental setup.}
 We evaluate ScienceQA and the English version of LogiQA~2.0, retaining exactly
 four answer options per question. For ScienceQA, visual information is
 represented by the official image-only captions because Gemma-3-1B is a
 text-only backbone. This is a \emph{four-choice caption-text protocol}, not an
 evaluation of full multimodal ScienceQA. The matched training, validation, and
 test sets contain 2,467/890/1,004 examples for ScienceQA and
 10,208/1,513/1,572 examples for LogiQA~2.0.
 
 We rebuild the splits to exclude normalized question/context duplicates with
 permuted answer options, shared nontrivial contexts, and near duplicates with
 five-word-shingle Jaccard similarity of at least $0.90$. The official test
 inputs and labels are preserved. Training rationales use official ScienceQA
 solutions where available; missing training explanations are completed using
 GPT-6 Astra. LogiQA training rationales are generated using the same annotator.
 Rejected or provider-filtered explanations are excluded uniformly from all
 matched training arms. No validation or test questions are submitted for
 rationale annotation, and test examples are not supplied to training jobs.
 This isolation concerns our task-specific fine-tuning, not unknown exposure
 during foundation-model pretraining.
 
 All task-specific teachers and students use the same
 \texttt{google/gemma-3-1b-it} backbone. We compare the untouched base model with
 answer-only SFT (AO), reasoning-first SFT (RF), answer-first SFT without
 distillation (AF), and RPAF. The trained methods use the same eligible examples,
 ten training epochs, LoRA rank~256, scaling~512, dropout~0.05, learning rate
 $10^{-4}$, and effective batch size~128. We use seeds $\{17,23,42\}$ and select
 checkpoints by validation accuracy only. 
 
 For RPAF, a validation-selected RF teacher caches all four logits and
 probabilities for each training example after receiving its annotated rationale
 as privileged context. The answer-first student learns from these distributions
 using the same correctness-gated KL objective, temperature $T=1$, and
 $\beta=1$ as in the binary setting. The student does not receive the rationale
 before its answer. At inference, the decision vocabulary is
 $\mathcal{C}=\{A,B,C,D\}$, with each label represented by one canonical answer
 token. PSI obtains the prediction directly from the four next-token logits:
 \begin{equation}
 \hat{y}_{\mathrm{PSI}}
 =
 \arg\max_{c\in\mathcal{C}} z_c(x).
 \end{equation}
 Thus, extending RPAF to four classes does not require an additional
 classification head or any generated output tokens.
 
 \begin{table*}[t]
 \centering
 \small
 \caption{Four-class test accuracy (\%). Trained methods report mean $\pm$
 sample standard deviation over three seeds. Untouched base results are single
 evaluations. AO, AF, and RPAF use direct four-way readout; RF and the
 reasoning-first base generate a rationale before the answer. ScienceQA uses
 the four-choice official-caption text protocol. Bold indicates the highest
 mean accuracy, not statistical significance.}
 \label{tab:rq6_multiclass_accuracy}
 \begin{tabular}{lcc}
 \toprule
 Method & ScienceQA & LogiQA 2.0 \\
 \midrule
 Base, direct classification
 & $49.60$ & $34.03$ \\
 Base, reasoning-first decoding
 & $53.88$ & $31.23$ \\
 AO SFT
 & $82.27\pm1.21$ & $41.20\pm1.70$ \\
 RF SFT
 & $79.71\pm0.55$ & $40.18\pm1.61$ \\
 AF SFT, no KD
 & $79.65\pm0.60$ & $45.59\pm1.06$ \\
 RPAF--PSI
 & $\mathbf{82.40}\pm1.97$ & $\mathbf{50.04}\pm0.51$ \\
 \bottomrule
 \end{tabular}
 \end{table*}
 
 \paragraph{Accuracy results.}
 Table~\ref{tab:rq6_multiclass_accuracy} shows that RPAF remains effective in the
 four-class setting, although the accuracy benefit depends on the benchmark.
 The clearest improvement occurs on LogiQA~2.0, where RPAF reaches
 $50.04\pm0.51\%$, compared with $41.20\pm1.70\%$ for AO and
 $45.59\pm1.06\%$ for AF without KD. The corresponding improvements are
 8.84 and 4.45 percentage points. Using 10,000 paired bootstrap resamples over
 training seeds and option-order-invariant test-case clusters, the adjusted
 intervals are $[5.53,12.03]$ and $[1.47,7.32]$ percentage points, respectively.
 Both intervals exclude zero. The statistical analysis retains the original
 within-dataset family-wise correction over all three prespecified contrasts.
 
 The ScienceQA result is more modest. RPAF obtains $82.40\pm1.97\%$, only
 0.13 percentage points above AO. Although its mean accuracy exceeds AF
 without KD by 2.76 points, the adjusted interval for that difference is
 $[-0.23,5.76]$ and includes zero. Consequently, ScienceQA does not establish a
 robust accuracy advantage. These results support the applicability of RPAF to
 four-class decisions, but not a claim of uniform quality improvement across
 all multi-class tasks.
 
 \paragraph{Zero-decode inference and decision consistency.}
 We compare PSI with constrained one-token decoding using the same RPAF
 checkpoint and input prompt. Both paths use explicit mask-relative position
 IDs and the same canonical $A,B,C,D$ tie-breaking rule. The final evaluator
 records zero prediction disagreements across 32,484 paired test decisions,
 including the evaluated classifier controls. Thus, for the evaluated inputs,
 PSI preserves the constrained one-token decision while eliminating output-token
 generation.\footnote{The reported results use the corrected evaluator. Position
 handling and tie-breaking differences were identified after initial test
 evaluation and corrected without changing training data, hyperparameters,
 weights, or selected checkpoints. The original measurements were retained.}
 
 \begin{table*}[t]
 \centering
 \small
 \caption{Four-class inference efficiency on one AMD MI300X GPU per dataset,
 using BF16 inference with unmerged LoRA adapters. QPS is synchronized
 model-call throughput. The same 64 label-independent test IDs are used for
 all readouts, with three excluded warmup batches. Values are averaged over
 three seeds. One-token comparisons use the same RPAF checkpoints; RF denotes
 the RF-SFT baseline with full reasoning-first generation. Speedups are means
 of paired per-seed ratios, not ratios of rounded mean QPS.}
 \label{tab:rq6_multiclass_efficiency}
 \begin{tabular}{lrrrrr}
 \toprule
 Dataset & Batch
 & PSI QPS $\uparrow$
 & One-token QPS $\uparrow$
 & Speedup vs. one-token
 & Speedup vs. RF \\
 \midrule
 ScienceQA & 1
 & 17.58 & 15.73 & $1.12\times$ & $47.00\times$ \\
 ScienceQA & 8
 & 128.08 & 117.01 & $1.10\times$ & $138.30\times$ \\
 ScienceQA & 32
 & 271.63 & 253.95 & $1.07\times$ & $95.64\times$ \\
 \midrule
 LogiQA 2.0 & 1
 & 17.85 & 16.31 & $1.10\times$ & $121.17\times$ \\
 LogiQA 2.0 & 8
 & 132.63 & 125.28 & $1.06\times$ & $154.16\times$ \\
 LogiQA 2.0 & 32
 & 240.87 & 228.69 & $1.05\times$ & $77.86\times$ \\
 \bottomrule
 \end{tabular}
 \end{table*}
 
 \paragraph{Inference efficiency.}
 Table~\ref{tab:rq6_multiclass_efficiency} separates two sources of efficiency.
 Relative to RF-SFT with full reasoning generation, PSI achieves observed QPS
 ratios of approximately $47\times$--$154\times$. This reflects the removal of
 rationale decoding from the inference path. Relative to the stronger
 same-checkpoint one-token baseline, the improvement is smaller:
 approximately 5--12\% in mean paired QPS across the evaluated batch sizes.
 For example, at batch~32, ScienceQA throughput increases from 253.95 to
 271.63 questions per second, while LogiQA throughput increases from 228.69
 to 240.87 questions per second.
 
 These measurements do not imply that RPAF is inherently faster than every
 zero-decode classifier. AO and AF already make their decisions through a
 single direct readout, and PSI does not consistently exceed their throughput.
 Moreover, the timing workload contains only 64 questions, giving only two
 timed batches at batch~32; the speed ratios are descriptive rather than
 statistical significance claims.
 
 \paragraph{Answer to RQ6.}
 RPAF extends beyond binary entity matching to four-class question answering
 without changing its core privileged-supervision mechanism or requiring
 rationale generation at inference time. The resulting student provides
 supported accuracy gains over the main AO and AF baselines on LogiQA~2.0,
 while ScienceQA shows no robust accuracy improvement. PSI preserves the
 constrained one-token decisions and offers a modest additional throughput
 benefit over that decoding baseline, alongside much larger savings relative
 to full reasoning generation. The supported conclusion is therefore
 \emph{functional generalization to four-class decisions with task-dependent
 quality gains}, rather than universal superiority across arbitrary class
 counts, benchmarks, or backbone families.

\subsection{RQ7: Can RPAF Generalize to Listwise Relevance Ranking?}
\label{sec:rq7_relevance}

\paragraph{Motivation and task.}
The preceding experiments consider decision making among two or four
labels. We next investigate whether reasoning privileged supervision
can improve the listwise ranking capability of small language models
while preserving inference without autoregressive decoding.
Given a query $q$ and a fixed candidate set
$D_q=\{d_1,\ldots,d_n\}$, the model must order the passages by
relevance. Each candidate is assigned a distinct identifier
$\ell_i$ represented by a single token. At the \texttt{Ranking:}
boundary, we extract its next token logit and sort the candidates:
\begin{equation}
 s_i=z_{\ell_i}(q,D_q),
 \qquad
 \widehat{\pi}_q=
 \operatorname{argsort}^{\downarrow}_{i\in\{1,\ldots,n\}}s_i.
\end{equation}
This readout uses one prefill forward pass and generates neither a
ranking sequence nor a rationale. Ranking based on the logits of
candidate identifier tokens has previously been explored by
FIRST~\citep{reddy2024first}. Our contribution concerns the
effectiveness of reasoning privileged supervision under this
efficient decision interface.
This experiment uses relevance fine tuning specifically for this
task rather than directly reusing adapters trained for entity matching.

\paragraph{Training data and held out evaluation.}
The common training cohort contains 15{,}966 queries: 9{,}972 from
Rank-DistiLLM~\citep{schlatt2025rankdistillm} and 5{,}994 from the
twelve ReasonEmbed domains~\citep{chen2026reasonembed}.
A shared annotation filter excludes 34 of the initial
16{,}000 training examples.

We preserve the published Rank-DistiLLM reference orders.
ReasonEmbed positive and negative relevance tiers are converted
to complete reference orders using deterministic ordering
within ties.
Comparative rationales are generated with GPT-6 Astra only for
training queries. All learned methods use the same eligible query
cohort while retaining their method specific supervision.

We evaluate on five separately reported benchmark groups:
TREC-DL from 2019 through 2023 (308 queries, five tasks)
~\citep{craswell2020trecdl};
four BEIR subsets, namely TREC-COVID, DBPedia-Entity,
SciFact, and NFCorpus (1{,}073 queries, four tasks)
~\citep{thakur2021beir};
BRIGHT (1{,}384 queries, twelve tasks)
~\citep{su2025bright};
R2MED (876 queries, eight tasks)
~\citep{zhang2026r2med};
and independent custom ReasonEmbed evaluation subsets
(1{,}200 queries, twelve tasks).
This totals 4{,}841 queries across 41 tasks.

BEIR4 represents four selected BEIR datasets rather than the
complete BEIR collection. Custom12 is not an official
BRIGHT or ReasonEmbed benchmark.
We find no exact query text overlap between training and
evaluation cohorts after normalization of capitalization
and whitespace. This does not establish the absence of
semantic overlap or exposure during foundation model pretraining.

Every method receives the same frozen candidate identifiers
and prepared passage text, with at most 100 candidates and
a model context limit of 32{,}768 tokens.
We do not rerun retrieval or replace candidate pools for
individual methods.
The fifteen NFCorpus queries with no lexical hits remain
in the evaluation. Their scoring procedure is skipped,
their ranking is empty, and their nDCG is zero.
Evaluation queries and labels are excluded from optimization,
rationale annotation, and checkpoint selection.

\paragraph{Matched training setup and baselines.}
All learned students use \texttt{google/gemma-3-1b-it},
LoRA rank~256, scaling~512, dropout~0.05,
learning rate $10^{-4}$, and effective batch size~128.
The training budget is five epochs, corresponding to
625 optimizer steps, with seeds $\{42,43,44\}$.
We use the final epoch specified in advance rather than
selecting the best score on the evaluation data.

The AF and RPAF relevance checkpoints were frozen before
the additional baseline comparison and were not retrained.

\textbf{AF SFT} learns the reference ranking followed by
its rationale using supervised cross entropy.

\textbf{RPAF} adds knowledge distillation with a correctness
gate, using $T=1$ and $\beta=1$.
Its frozen Gemma teacher follows the reasoning first
generation paradigm and receives the training rationale
before scoring candidate identifiers. In contrast,
the student must predict without access to this privileged
reasoning context.
Distillation uses the full candidate distribution and
is enabled only when the teacher's top candidate belongs
to the acceptable highest reference tier.

We additionally evaluate three ranking objectives.
\textbf{RankNet} uses mean pairwise logistic ranking
loss~\citep{burges2005ranknet}.
\textbf{FIRST} uses language model supervision over ranking
sequences together with a RankNet term weighted by the inverse
of reference ranks. The ranking loss weight is set to
10~\citep{reddy2024first}.
\textbf{ADR-MSE} applies the Approx Discounted Rank MSE
loss from Rank-DistiLLM to the Gemma candidate scores,
with $\alpha=1$~\citep{schlatt2025rankdistillm}.

These baselines are adaptations using the same backbone
and optimizer update budget rather than reproductions
of their original complete systems.
In particular, ADR-MSE transfers the ranking loss without
reproducing the original two stage ELECTRA system.
Using the same training examples and number of optimizer
updates does not necessarily equalize total FLOPs or
training cost.

\paragraph{Metric and reporting.}
We report nDCG@10 using the relevance gains specified
by each benchmark and the complete query relevance
judgments to compute ideal DCG. This includes relevant
documents outside the candidate pool.
Candidates without relevance judgments receive zero gain.
Query scores are averaged within each task, and the
resulting task means are averaged within each benchmark group.

Learned methods report the mean and sample standard
deviation over three student seeds, multiplied by~100.
We do not compute a single average across all five groups.

We additionally report the original ranking produced
by the first stage retrieval system as a performance
reference and target for the lightweight learned rerankers.

TREC-DL5 and BEIR4 use BM25 retrieval, including
Anserini/Lucene BM25 for NFCorpus.
BRIGHT12 uses ReasonIR-8B, while R2MED8 uses
E5-Mistral-7B-instruct.
For BRIGHT, the ReasonIR retrieval stage uses queries
expanded with GPT-4, as provided by the dataset.
The learned rerankers instead receive the original queries.
All candidate sets and initial rankings are frozen
before reranking.

This reference represents the ranking quality of
existing retrieval systems. It is neither an oracle
upper bound nor a learned baseline using the same backbone.
No corresponding native retrieval reference is reported
for the constructed Custom12 collections.

\begin{table*}[t]
\centering
\small
\setlength{\tabcolsep}{4pt}
\caption{
Listwise relevance ranking performance measured by
nDCG@10 $\times 100$.
All learned methods use the same Gemma-3-1B backbone
and training setup\tnote{a}. 
Results are reported as mean $\pm$ sample standard
deviation over three seeds.
The original first stage retrieval performance serves
as an external reference target rather than a baseline
using the same backbone.
Bold indicates the highest mean among the evaluated
learned rerankers in each column.
Bold does not indicate statistical significance
or state of the art performance.
Custom12 is reported separately from official benchmarks.
}
\label{tab:rq7_relevance_quality}
\begin{tabular}{lccccc}
\toprule
Method
& TREC-DL5
& BEIR4
& BRIGHT12
& R2MED8
& Custom12 \\
\midrule
\multicolumn{6}{l}{
\textit{First stage retrieval reference (target)}
} \\
BM25 / Dense Retrieval
& $39.26$
& $47.83$
& $30.44$
& $24.92$
& -- \\
\midrule
\multicolumn{6}{l}{
\textit{Learned rerankers using Gemma-3-1B}
} \\
AF SFT
& $31.83\pm4.42$
& $26.00\pm7.57$
& $8.72\pm1.89$
& $9.94\pm2.52$
& $26.01\pm2.09$ \\
RankNet adaptation
& $22.56\pm3.59$
& $17.89\pm3.20$
& $5.32\pm0.86$
& $4.77\pm1.46$
& $15.05\pm0.35$ \\
FIRST adaptation
& $35.36\pm17.34$
& $29.54\pm18.72$
& $10.33\pm7.57$
& $9.19\pm8.08$
& $27.95\pm21.05$ \\
ADR-MSE adaptation
& $20.67\pm3.28$
& $16.34\pm2.10$
& $4.70\pm0.99$
& $3.61\pm0.94$
& $14.93\pm0.65$ \\
\rowcolor{blue!10}
\textbf{RPAF with PSI (Ours)}
& $\mathbf{39.96}\pm1.22$
& $\mathbf{43.77}\pm1.58$
& $\mathbf{17.20}\pm0.89$
& $\mathbf{14.79}\pm0.71$
& $\mathbf{45.06}\pm1.42$ \\
\bottomrule
\end{tabular}
\begin{tablenotes}
\footnotesize
\item[a] *All models are trained with budget
of five epochs (625 optimizer steps) without extensive
hyperparameter tuning.
\end{tablenotes}
\end{table*}

\paragraph{Results and interpretation.}
Table~\ref{tab:rq7_relevance_quality} shows that RPAF
achieves the highest mean nDCG@10 across three seeds
among all evaluated learned rerankers using the same
Gemma backbone in each of the five benchmark groups.

Compared with conventional answer first SFT,
RPAF improves nDCG@10 from $31.83$ to $39.96$
on TREC-DL5 and from $26.00$ to $43.77$ on BEIR4,
corresponding to relative improvements of $25.5\%$ and $68.3\%$, respectively.
The gains also extend to BRIGHT12 ($97.2\%$),
R2MED8 ($48.8\%$), and Custom12 ($73.2\%$).

These results show that reasoning privileged supervision
consistently improves the observed listwise ranking
performance of the 1B student compared with conventional
answer first SFT.
RPAF also achieves the highest mean performance across
the three seeds among the evaluated alternative ranking
objectives.

The original retrieval rankings provide an additional
perspective on the achieved ranking quality.
RPAF exceeds the original retrieval ranking on TREC-DL5
and approaches its performance on BEIR4, while remaining
below the retrieval references on BRIGHT12 and R2MED8.
The latter benchmarks use larger dense retrieval models,
including ReasonIR-8B and E5-Mistral-7B.
These comparisons provide performance targets rather
than evidence of equivalent model capacity or overall
retrieval efficiency.

The results also have limitations.
FIRST exhibits substantial variation across random seeds,
and its model trained with seed 43 outperforms the
corresponding RPAF model in every reported group.
Consequently, the observed advantage of RPAF concerns
the mean across three seeds rather than superiority
under every random seed.
Moreover, improvements over the learned rerankers
do not necessarily imply improvements over the
original retrieval rankings.

\paragraph{Answer to RQ7.}
RPAF generalizes from classification with a small
number of labels to listwise relevance ranking
with up to 100 candidate identifiers.

Using the same Gemma-3-1B backbone, reasoning privileged
supervision consistently improves mean nDCG@10
compared with conventional answer first SFT across
all five benchmark groups, with relative gains
ranging from $25.5\%$ to $97.2\%$.

These improvements are achieved while preserving
a ranking interface that requires one prefill pass
and generates no output tokens.
The results support the effectiveness of RPAF
for improving the ranking capability of lightweight
language models, without establishing universal
superiority over existing retrieval systems.

This experiment evaluates ranking quality and
does not include additional measurements of
ranking latency or inference throughput.

%% file: text/5_discussion.tex
\section{Discussion }

\paragraph{Limitations.}
While RPAF demonstrates promising results across different decision
tasks, several limitations remain. First, the current formulation
primarily targets tasks with well-defined decision spaces and
canonical label tokens. Extending this paradigm to open-ended
generation and sequential decision making requires further
investigation. Second, the observed quality improvements vary across tasks, and further evaluation across student architectures, model scales, and
supervision regimes would help establish the broader applicability
of RPAF.

\paragraph{Comparison with emerging decision models.}
Recent decision models, such as Jev and Microsoft-Decision-1.1,
have demonstrated the practical value of directly producing
structured decisions without autoregressive text generation.
While these models offer fast and cost-efficient inference,
their decision-oriented interfaces do not natively support
rationale generation, and task-specific adaptation may be
limited to instruction and decision-criteria engineering
when model parameters are inaccessible.
In contrast, RPAF provides a flexible training framework
that adapts existing language models to specialized decision
tasks through reasoning-privileged supervision, while
preserving both efficient zero-decode prediction and
optional rationale generation within the same model.

%% file: text/6_conclusion.tex
\section{Conclusion}
In this work, we propose Reasoning-Privileged Answer-First (RPAF)
tuning, which transfers reasoning-informed decision knowledge from
a teacher to an answer-first student through correctness-gated
distillation. Combined with Prefill-Softmax Inference (PSI), RPAF
enables immediate decisions from a single prefill pass while
preserving optional rationale generation. Experiments across entity
matching, multiple-choice question answering, and listwise relevance
ranking demonstrate competitive decision quality, substantial
throughput improvements over full reasoning generation, and promising
data efficiency. More broadly, our findings suggest that reasoning
can serve as privileged supervision during training rather than
mandatory computation during inference, providing a practical
direction for efficient and flexible language model services.

%% file: text/7_appendix.tex
\section{Additional Method and Experimental Details}
\label{app:placeholder}

\subsection{Comparison of Inference Baselines}
\label{app:baseline_comparison}

\begin{figure*}[t]
    \centering
    \includegraphics[width=0.995\textwidth]{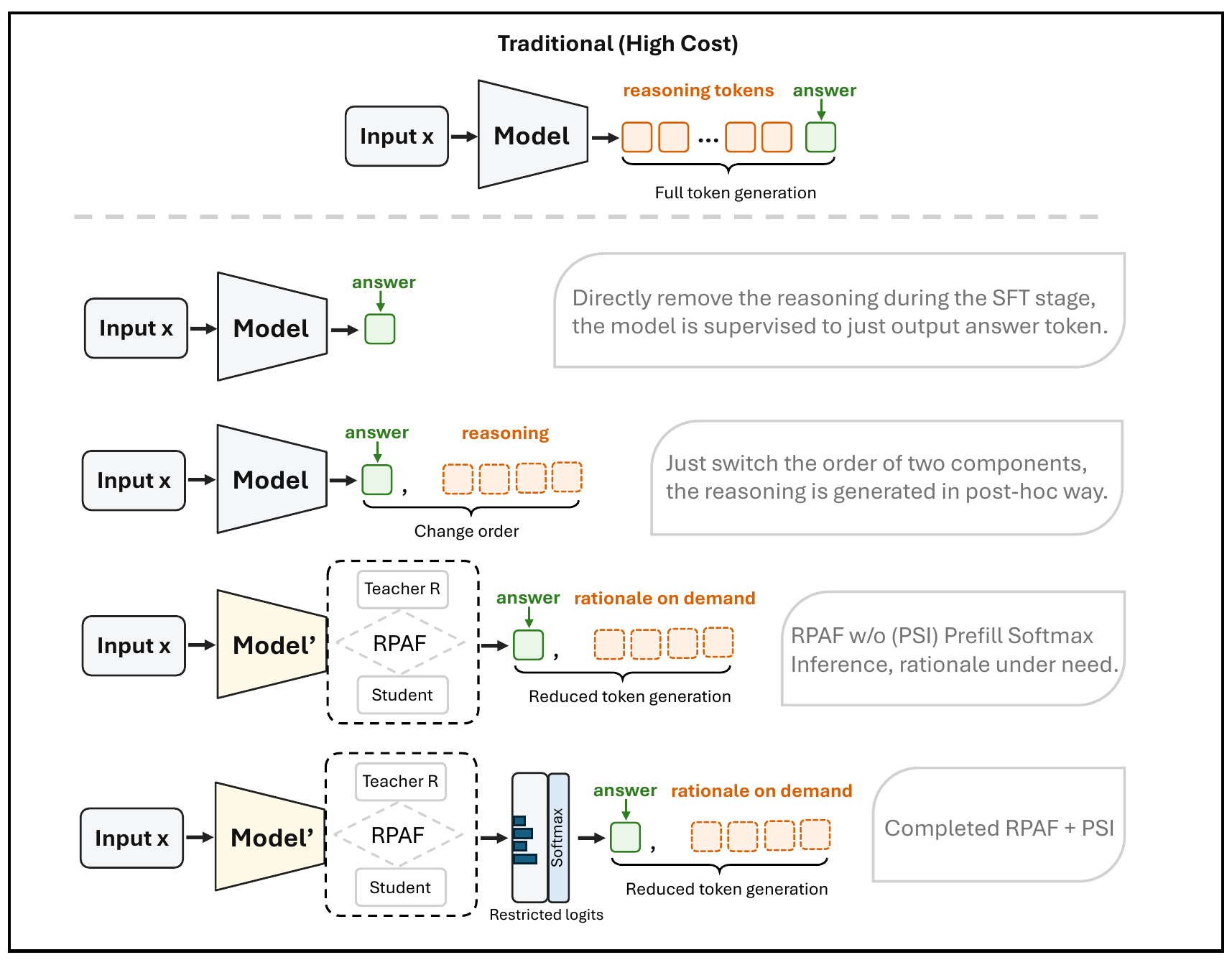}
    \caption{
    \textbf{Comparison of inference strategies.}
    From top to bottom:
    \textbf{(1) Traditional Reasoning-First:}
    Generates the full reasoning sequence before producing the answer,
    incurring substantial decoding overhead.
    \textbf{(2) Answer-Only SFT:}
    Removes reasoning supervision and directly trains the model
    to predict the answer, sacrificing the benefits of rationale-based learning.
    \textbf{(3) Answer-First SFT:}
    Reorders the output sequence to predict the answer before the rationale,
    while retaining conventional supervised fine-tuning.
    \textbf{(4) RPAF without PSI:}
    Transfers reasoning knowledge from a reasoning-first teacher
    to an answer-first student, enabling direct answer generation
    with optional rationale decoding.
    \textbf{(5) RPAF with PSI (Ours):}
    Further eliminates autoregressive answer decoding through
    Prefill-Softmax Inference (PSI), extracting the decision directly
    from restricted answer-token logits in a single forward pass,
    while preserving optional rationale generation.
    }
    \label{fig:baseline_comparison}
\end{figure*}

Figure~\ref{fig:baseline_comparison} illustrates the differences
between conventional reasoning-based inference, alternative
answer-first strategies, and our proposed RPAF framework.

\begin{figure}
    \centering
    \includegraphics[width=0.9\linewidth]{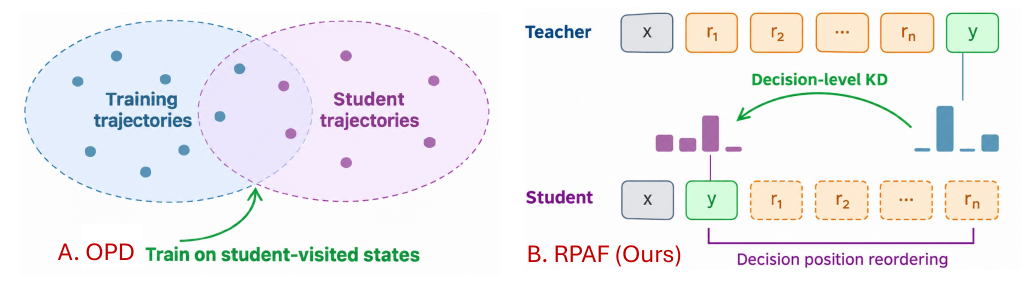}
    \caption{
\textbf{Conceptual comparison between on-policy distillation (OPD) and RPAF.}
    \textbf{(A)} OPD addresses the distribution mismatch between offline
    training trajectories and trajectories induced by the student's own
    policy during inference. It shifts the distillation process toward
    the student-induced state distribution by collecting on-policy rollouts.
    \textbf{(B)} RPAF instead addresses the discrepancy between
    reasoning-conditioned and reasoning-free decision distributions,
    introduced by moving the decision ahead of rationale generation.
    Rather than adapting the trajectory sampling distribution, RPAF
    reorganizes the output sequence and directly aligns
    $p_S(y\mid x)$ with the privileged teacher distribution
    $p_T(y\mid x,r)$, enabling decision-level knowledge transfer
    without student rollouts.
}
    \label{fig:OPD}
\end{figure}